\documentclass[10pt,letterpaper]{article}
\ifdefined\pdfminorversion\pdfminorversion=7\fi
\usepackage[T1]{fontenc}
\usepackage{amsmath,amssymb}
\usepackage[numbers,sort&compress]{natbib}
\usepackage[preprint,logo]{agibot_enerverse}
\usepackage{microtype}
\usepackage{pifont}
\usepackage{capt-of}
\usepackage{needspace}
\newcommand{\PaperTitle}{XMan-VLA: Training and Execution Recipes\\for Everyday Humanoid Manipulation}
\newcommand{\ReportAuthorFont}{\normalfont\rmfamily\color{black}}
\newcommand{\ReportAuthorRow}[1]{{\ReportAuthorFont\normalsize #1}}
\newcommand{\ReportAuthorSep}{\hspace{0.65em}}
\newcommand{\ReportAuthors}{%
  \ReportAuthorRow{%
    Guodong Zhang\textsuperscript{1,2,*}\ReportAuthorSep
    Fangyu Sun\textsuperscript{1,2,*}\ReportAuthorSep
    Ao Shen\textsuperscript{1,*}\ReportAuthorSep
    Tengyu Hou\textsuperscript{1,2}\ReportAuthorSep
    Zhongyuan Liu\textsuperscript{1}\ReportAuthorSep
    Zhengyuan Xie\textsuperscript{1}}\\[2pt]
  \ReportAuthorRow{%
    Yilong Chen\textsuperscript{1,3}\ReportAuthorSep
    Haonan Li\textsuperscript{1}\ReportAuthorSep
    Yeyan Zhang\textsuperscript{1}\ReportAuthorSep
    Siyuan He\textsuperscript{1}\ReportAuthorSep
    Shoujing Zhu\textsuperscript{1}\ReportAuthorSep
    Zhihui Peng\textsuperscript{1,\textdagger}\ReportAuthorSep
    Chengcheng Xu\textsuperscript{1,\ding{41}}}\\[5pt]
  {\ReportAuthorFont\small
    \textsuperscript{1}AGIBOT X-Lab\quad
    \textsuperscript{2}Shanghai Jiao Tong University\quad
    \textsuperscript{3}Nanyang Technological University}\\[1pt]
  {\ReportAuthorFont\footnotesize
    \textsuperscript{*}Equal contribution\qquad
    \textsuperscript{\ding{41}}Corresponding author\qquad
    \textsuperscript{\textdagger}Project leader}\\[4pt]
  {\ReportAuthorFont\normalsize
    \textbf{Project Page}\enspace\url{https://xman-vla.github.io/}}%
}
\newcommand{\ReportDate}{}
\newcommand{\ReportHeaderTitle}{XMAN-VLA}
\newcommand{\ReportHeaderOrganization}{AGIBOT X-LAB}

\input{report_page_style}
\usepackage{booktabs}
\usepackage{array}
\usepackage{tabularx}
\usepackage{colortbl}
\definecolor{tablegray}{RGB}{240,242,245}
\definecolor{tableblue}{RGB}{234,242,255}
\NewDocumentCommand{\AblationRow}{m m o}{%
  #1 & #2 &
  \IfNoValueTF{#3}{& &}{#3}\\
}

\title{\PaperTitle}
\author{\ReportAuthors}
\date{\ReportDate}
\begin{document}
\pagestyle{xmanreport}
\maketitle
\suppressfloats[t]
\noindent\begin{minipage}{\linewidth}
  \centering
  \includegraphics[width=\linewidth]{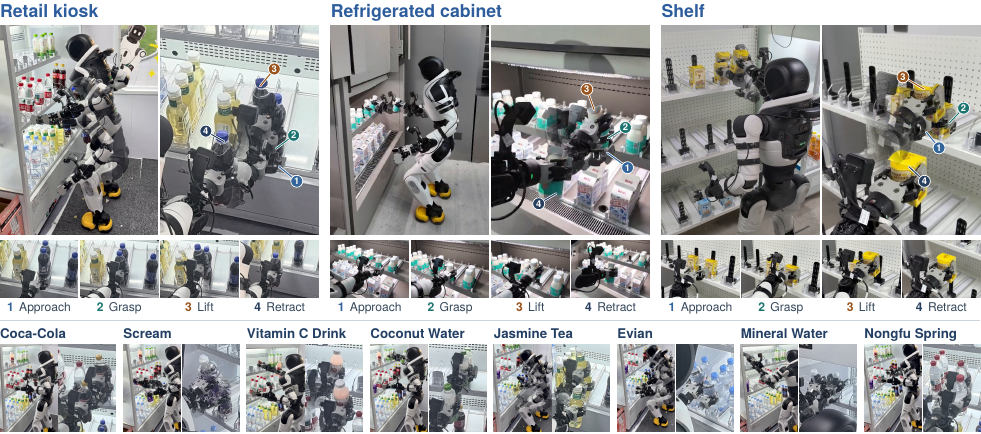}
  \captionof{figure}[Real-world deployment of XMan-VLA on the AgiBot X2]{\textbf{Real-world deployment of XMan-VLA on the AgiBot X2 in different scenes.}
  The robot retrieves a bottled drink at a retail kiosk (left) and picks products from a refrigerated cabinet (center) and a shelf (right).
  Each upper panel pairs an external view with a close-up of the grasp. The numbered frames show the approach, grasp, lift, and retraction.
  The bottom row shows eight other products the robot retrieved at the same kiosk.}
  \label{fig:retail_grasp_demo}
\end{minipage}\par
\begingroup
\emergencystretch=5em\tolerance=5000
\begin{abstract}
\begingroup
Adapting a pretrained vision--language--action (VLA) model to a humanoid requires the robot to coordinate its body, identify the requested object, and recover from errors during execution. We present XMan-VLA, a three-stage system for autonomous drink retrieval on the AgiBot X2. First, we align the policy to X2's kinematics using language-conditioned motion data without images. Second, we fine-tune it on robot demonstrations with target-region supervision, action-validity masks, and a kinematic loss. Third, we align action chunks with observation timestamps, incorporate expert corrections through dataset aggregation (DAgger), and train a grasp expert with online reinforcement learning. In X-sim, XMan-VLA with $\pi_{0.5}$ and ground-truth bounding boxes retrieves the requested drink in 98 of 100 trials, compared with 40 of 100 for direct fine-tuning. Mean completion time on successful trials falls from 24.0 to 12.6\,s.
To the best of our knowledge, XMan-VLA is the first VLA-based humanoid manipulation system to enter commercial operation at retail kiosks for autonomous drink service. Using online product localization, it operates in \textbf{more than four cities in China} and has \textbf{fulfilled 98\% of more than 10,000 real customer requests without operator intervention}.
\par\endgroup
\end{abstract}

\endgroup
\section{Introduction}
\label{sec:introduction}

\begin{figure}[t]
  \centering
  \includegraphics[width=\linewidth]{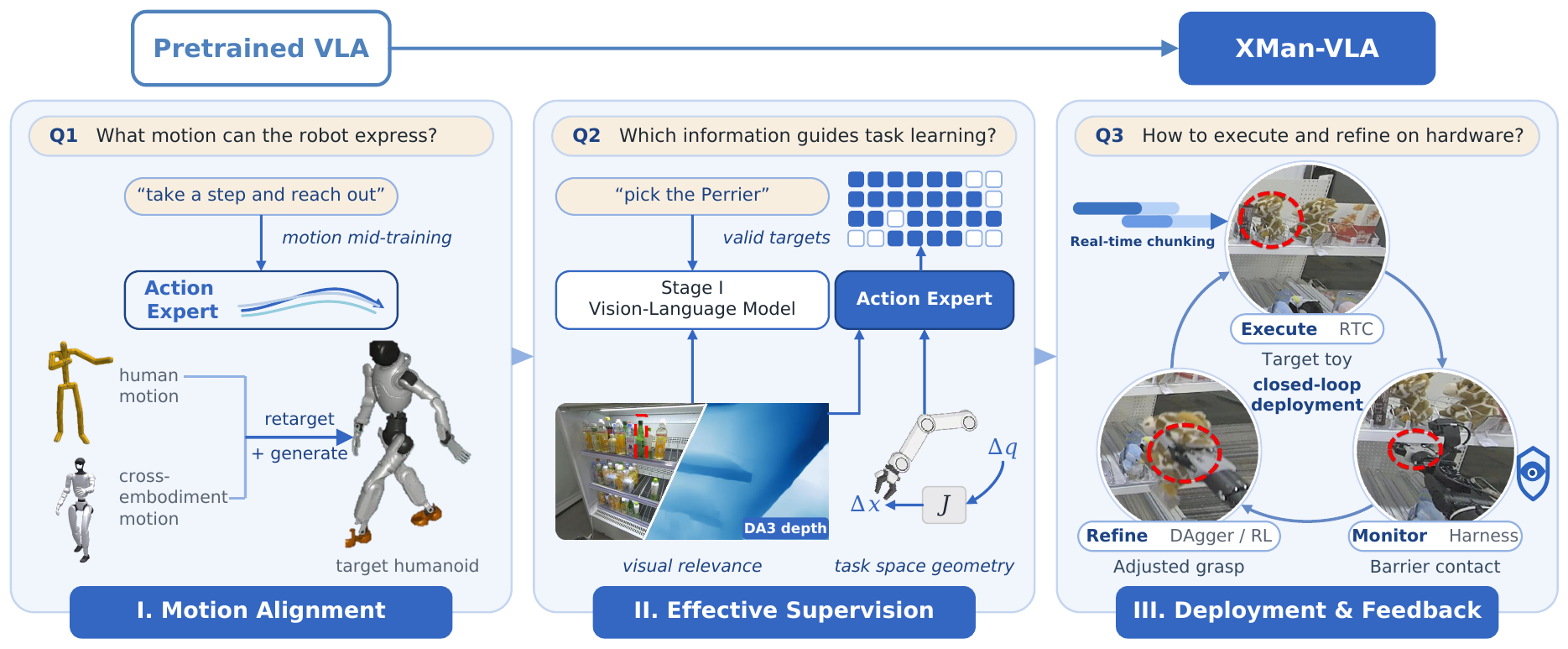}
  \caption{\textbf{Overview of XMan-VLA.} Starting from a pretrained VLA ($\pi_{0.5}$~\cite{pi05}, GR00T~N1.7~\cite{groot_n17}, or LingBot-VLA~2.0~\cite{lingbot_v2}), the three-stage recipe answers three questions. \textbf{(I) Motion alignment:} human and cross-embodiment motion is retargeted to the target humanoid and complemented by generated motion, and language-conditioned motion training updates the language model and action expert. \textbf{(II) Effective supervision:} object cues direct learning toward relevant image regions, time--channel masks select valid targets, and kinematic and Jacobian-based supervision relate small joint displacements $\Delta q$ to task-space displacements $\Delta x\approx J\,\Delta q$. \textbf{(III) Deployment and feedback:} { The robot executes overlapping action chunks and monitors contact. Expert corrections update the VLA, and a separate RL actor learns from executed actions.}}
  \label{fig:overview}
\end{figure}

\begingroup
Imagine a humanoid robot helping people with everyday requests, such as fetching a snack from a shelf or a drink from a freezer. Such tasks are routine for people, yet turning them into dependable robot services remains difficult. The robot must identify the requested object among alternatives, coordinate its body to reach and grasp it, and complete the task without human assistance.
A wrong target, an unstable grasp, or delays between actions can interrupt the entire service and force the user to intervene. Practical deployment therefore requires the robot to complete these ordinary requests consistently, with timely execution and the ability to correct errors as they arise. This gap between everyday expectations and unreliable robot behavior motivates our central question: \emph{how can pretrained vision--language--action (VLA) models be adapted and executed to make everyday manipulation dependable on a target humanoid?}
\par\endgroup

\begingroup
Pretrained VLAs such as $\pi_{0.5}$~\cite{pi05}, GR00T~N1.7~\cite{groot_n17}, and LingBot-VLA~2.0~\cite{lingbot_v2} learn manipulation priors from images, language, and robot trajectories. We study how to adapt these priors to the AgiBot X2 humanoid for drink retrieval in a retail kiosk (Figure~\ref{fig:retail_grasp_demo}).
\par\endgroup

Three challenges arise in this setting. First, the robots used during pretraining may have different joint layouts and ranges of motion from X2. Direct fine-tuning must learn both how to move the target body and how to perform the task from the same demonstrations.
Second, a demonstration provides uneven supervision. The requested bottle may occupy only a small part of the image, individual joint targets may be missing, and the same joint error can produce different hand displacements depending on the arm configuration. Third, X2 continues moving during inference. A new prediction must account for the commands already in progress, and the robot must recover if the gripper hits a shelf or misses the bottle.

\begingroup
We address these challenges with XMan-VLA, a three-stage recipe for training and executing humanoid manipulation policies (Figure~\ref{fig:overview}).
\par\endgroup

\paragraph{Stage I: Motion alignment.}
Motion alignment adapts the pretrained action expert to the target humanoid through intermediate training on language-conditioned kinematic data, without visual observations. We combine retargeted human and cross-embodiment motion with generated motion, pairing each sequence with descriptions grounded in the target robot's movement. A counterfactual language objective encourages the policy to use these descriptions when predicting motion. This establishes a motion prior suited to the target body as the starting point for subsequent visual task adaptation.

\paragraph{Stage II: Effective supervision.}
Effective supervision builds on the aligned motion prior by refining the inputs and training signals used for task adaptation. We address \emph{where to look} through attention supervision on the instructed object's region~\cite{guidedvla}, complemented by depth-aware input features~\cite{depthanything3}; \emph{what to learn from} through temporal and action-channel masks that retain valid targets; and \emph{how motion maps to the task} through kinematic input features and a Jacobian-based auxiliary loss that relates joint-space errors to task-space motion. Together, these choices support instruction-conditioned, precise manipulation on the target humanoid.

\paragraph{Stage III: Deployment and feedback optimization.}
\begingroup
{Real-time chunking (RTC)~\cite{rtc} aligns each new action chunk with the observation from X2 and the commands already committed to its controller. During data collection, the runtime monitor detects obstructed grasps and automatically initiates expert interventions for Dataset Aggregation (DAgger)~\cite{dagger}. At inference, the same event triggers a recovery prompt so X2 can retract and resume the task. A grasp expert trained by online reinforcement learning (RL) uses an RL token (RLT) that a frozen encoder extracts from the VLA's visual features~\cite{rl_token}. The expert learns from grasp and extraction outcomes and takes control only during grasping. The controller bounds the corrections and their first and second differences.}
\par\endgroup

Our main contributions are threefold:
\begin{itemize}
  \item \begingroup
  \textbf{Autonomous drink service in commercial retail kiosks.}
  To the best of our knowledge, XMan-VLA is the first VLA-based humanoid manipulation system to enter commercial operation at retail kiosks for autonomous drink service. At kiosks in \textbf{more than four cities in China}, XMan-VLA has \textbf{fulfilled 98\% of more than 10,000 real customer requests without operator intervention}.
  \par\endgroup
  \item \begingroup
  \textbf{A three-stage recipe for adapting pretrained VLAs.} We develop a training and execution recipe that aligns motion priors with the target body, guides task adaptation through visual relevance, target validity, and task-space geometry, and supports continuous execution and refinement from interaction.
  \par\endgroup
  \item \begingroup
  \textbf{A systematic evaluation on the retail kiosk task.} We use X-sim, our simulator for X2 drink retrieval, to compare XMan-VLA with direct fine-tuning on three VLA backbones. We evaluate successive stages of the recipe and ablate individual components to measure their contributions to task success, instruction following, and completion time.
  \par\endgroup
\end{itemize}

\section{Related Work}
\label{sec:related_work}

\paragraph{Embodiment alignment of VLA policies.}
\begingroup
Generalist VLAs learn across robot platforms through shared or embodiment-specific action interfaces~\cite{octo,rdt,pi05,groot_n17,lingbot_v2}. For humanoids, TrajBooster uses retargeted manipulation trajectories~\cite{trajbooster}, $\lambda_0$ pretrains on egocentric whole-body human data~\cite{lambda0}, and other work uses language-paired motion for whole-body control~\cite{humanoid_vla,leverb}. APT pretrains the action expert on vision--action data to improve instruction generalization~\cite{apt}. Before visual task fine-tuning, Stage~I trains the language model and action expert on retargeted human and robot motion and on generated trajectories, all expressed in the target humanoid's action space. With image tokens masked, the policy predicts the target robot's motion from its body state and descriptions of its movement. We compare this initialization with direct task fine-tuning across three VLA backbones (Table~\ref{tab:benchmark_comparison}).
\par\endgroup

\paragraph{Supervision for task adaptation.}
Prior work improves what a VLA learns from demonstrations along three separate directions. For visual relevance, policies receive visual prompts or traces~\cite{tracevla,vpvla,gaze_prompts}, reason about subgoals before acting~\cite{ecot}, or have their visual representations or attention heads shaped by auxiliary targets~\cite{reconvla,guidedvla}. For target validity, curation methods score and select data at the episode, sample, or frame level~\cite{cupid,scizor,frameskip}, while multi-embodiment training masks the action dimensions an embodiment lacks~\cite{octo,rdt}. For geometry, policies receive 3D or morphology-aware inputs~\cite{spatialvla,morphology_tokens}, or are supervised through forward kinematics and task-space trajectories~\cite{human_as_humanoid,dreamtrajectory}. Each direction is usually studied alone, mostly on fixed-base arms. Curation also keeps or discards whole units of data, whereas on a humanoid the validity of a target can change across time and action channels within one demonstration. Stage~II treats the three directions as joint design axes of adaptation. It combines instruction-matched object cues with region-attention supervision, time--channel validity masks, and kinematic conditioning with a Jacobian auxiliary loss that relates joint-space errors $\Delta q$ to task-space motion $\Delta x$.

\paragraph{Deployment and refinement.}
Action chunking improves temporal consistency~\cite{act,diffusionpolicy}, and asynchronous execution can reduce pauses caused by inference latency. Real-time chunking (RTC) inpaints each new chunk to agree with committed actions~\cite{rtc}. Other methods condition on action prefixes during training, condition on the state at which the new chunk starts, or add a lightweight correction head~\cite{ttrtc,vlash,a2c2}. Recent work compares these asynchronous execution strategies under a common protocol~\cite{async_study}. Motubrain studies the alignment of commands with observation timestamps~\cite{motubrain_async}. FluxVLA resamples the previous chunk at the next query time~\cite{fluxvla_engine}, and Action ControlNet conditions the action head on commands executed during the delay~\cite{action_controlnet}. Runtime monitors detect failures from policy consistency or internal VLA features~\cite{sentinel,safe_vla}, and recovery policies respond to detected failures~\cite{racer}. Deployment experience is reused through DAgger-style interventions~\cite{dagger,hgdagger,sirius} and intervention-aware RL on humanoids~\cite{rove}. It also supports real-world RL refinement with human-in-the-loop, residual, advantage-conditioned, or RL-token formulations~\cite{hilserl,resfit,recap,rl_token}, up to fleet-scale online post-training~\cite{sop}. SmoothRL~\cite{smoothrl} extends RL Token to asynchronous online learning by conditioning the actor and critic on the committed action prefix and restricting value gradients to the newly generated actions that are executed.
Stage~III uses observation-aligned RTC on X2, with a prefix that starts with the command held at observation time and extends through the reserved portion of the queue. A runtime monitor triggers recovery. Expert corrections supervise subsequent VLA updates through DAgger. The RLT expert learns grasp corrections while the VLA remains frozen.

\section{Problem Formulation}
\label{sec:setup}
\label{sec:formulation}

In the baseline, the policy predicts an action chunk $\widehat A_t=\pi_\theta(o_t,\ell,s_t)$ from a visual observation $o_t$, an instruction $\ell$, and proprioceptive state $s_t$. For $H$-step targets $A_t=a_{t:t+H-1}$, the imitation loss on robot demonstrations $\mathcal{D}_{\mathrm{task}}$ is
\begin{equation}
  \mathcal{L}_{\mathrm{IL}}(\theta)
  = \mathbb{E}_{(o_t,\ell,s_t,A_t)\sim\mathcal{D}_{\mathrm{task}}}
  \bigl[\ell_{\mathrm{act}}(\pi_\theta;\, o_t, \ell, s_t, A_t)\bigr],
  \label{eq:il}
\end{equation}
where $\ell_{\mathrm{act}}$ is the backbone's native action loss.

The direct fine-tuning baseline minimizes Eq.~\eqref{eq:il} starting from the pretrained parameters $\theta_0$. XMan-VLA starts from the same $\theta_0$ and first learns from motion samples $(\ell,s_t,A_t)\sim\mathcal{D}_{\mathrm{motion}}$ without images. Let $\operatorname{Train}(\theta,\mathcal{D},\mathcal{L})$ denote the parameters obtained by optimizing $\mathcal{L}$ on $\mathcal{D}$ from initialization $\theta$. The two training procedures are
\begin{equation}
  \begin{alignedat}{2}
    &\text{Direct fine-tuning} \qquad &\theta_{\mathrm{FT}} &=
      \operatorname{Train}(\theta_0, \mathcal{D}_{\mathrm{task}}, \mathcal{L}_{\mathrm{IL}}),\\
    &\text{XMan-VLA Stage I} &\theta_{\mathrm{I}} &=
      \operatorname{Train}(\theta_0, \mathcal{D}_{\mathrm{motion}}, \mathcal{L}_{\mathrm{I}}),\\
    &\text{XMan-VLA Stage II} \qquad &\theta_{\mathrm{II}} &=
      \operatorname{Train}(\theta_{\mathrm{I}}, \mathcal{D}_{\mathrm{task}}, \mathcal{L}_{\mathrm{II}}).
  \end{alignedat}
  \label{eq:adaptation}
\end{equation}
Direct fine-tuning and Stage~II use the same demonstrations $\mathcal{D}_{\mathrm{task}}$. Stage~II starts from the motion-aligned parameters $\theta_{\mathrm{I}}$ learned in Stage~I (Eq.~\eqref{eq:stage1}) and replaces $\mathcal{L}_{\mathrm{IL}}$ with $\mathcal{L}_{\mathrm{II}}$, which combines masked action supervision with visual and kinematic losses (Eq.~\eqref{eq:stage2}). Stage~III starts from $\theta_{\mathrm{II}}$, executes chunks with RTC, and updates the VLA with expert corrections. A separate grasp expert learns with the VLA frozen.

\begingroup\color{black}
\section{XMan-VLA: A Three-Stage Recipe}
\label{sec:method}

\subsection{Overview}
\label{sec:method_overview}

XMan-VLA adapts a pretrained VLA in three stages, each modifying one part of the problem in Section~\ref{sec:formulation}. Stage~I aligns the action expert to the target body with motion data (\S\ref{sec:stage1}, Figure~\ref{fig:motion_alignment}); Stage~II adapts the aligned policy to the task through visual guidance, masked action supervision, and kinematic augmentation (\S\ref{sec:stage2}, Figure~\ref{fig:effective_supervision}); Stage~III executes the policy on hardware and returns deployment experience to training (\S\ref{sec:stage3}, Figure~\ref{fig:deployment_feedback}). The training stages share the data-cleaning pipeline shown in Appendix Figure~\ref{fig:appendix_training_data}. Stage~I updates both the language model and the action expert while keeping the vision encoder frozen. We ablate individual components on $\pi_{0.5}$~\cite{pi05} and compare all four cumulative configurations on $\pi_{0.5}$, GR00T~N1.7~\cite{groot_n17}, and LingBot-VLA~2.0~\cite{lingbot_v2} (Table~\ref{tab:benchmark_comparison}). Table~\ref{tab:component_ablations} maps these stages and their individual design choices to the controlled component study.

\subsection{Stage I: Motion Alignment}
\label{sec:stage1}

\begin{figure}[t]
  \centering
  \includegraphics[width=\linewidth]{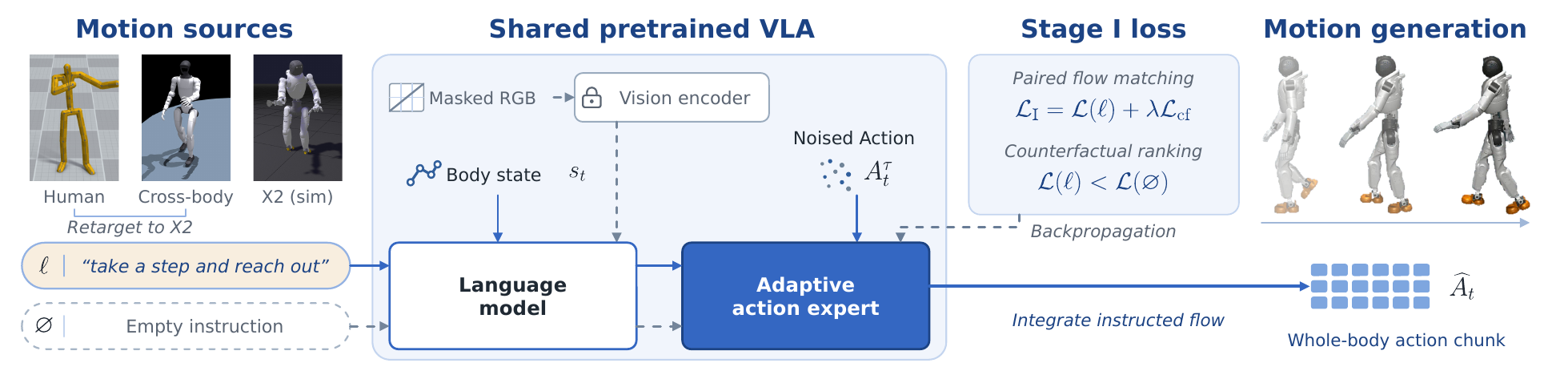}
  \caption{\textbf{Stage I: Motion alignment.} With image tokens masked and the vision encoder frozen, the language model and action expert learn to predict the next $H$ whole-body configurations, each with 39 dimensions. The counterfactual objective favors lower flow-matching loss under the correct instruction $\ell$ than under an empty instruction $\varnothing$ for the same state, target, noise, and flow time.}
  \label{fig:motion_alignment}
\end{figure}

\subsubsection{Motion sources and retargeting}
\label{sec:stage1_sources}

We draw motion data from three sources (Figure~\ref{fig:appendix_training_data}) and map them into the joint space of the target humanoid. The largest is about 250\,h of human motion from motion-capture and text--motion corpora, including LAFAN1~\cite{lafan1}, BONES-SEED~\cite{bones_seed}, and HumanML3D~\cite{humanml3d}, retargeted from the human skeleton to the robot. About 30\,h of cross-embodiment motion comes from Unitree G1 whole-body trajectories in the UnifoLM-WBT dataset~\cite{unifolm_wbt}, likewise retargeted to the target humanoid. Finally, 20\,h of simulated upper-body motion add reaches and arm configurations rarely seen in demonstrations.
Together, the sources cover low and far reaches, cross-body and overhead motion, and bimanual coordination. They contain none of the objects or scenes of the retail kiosk task, so their contribution is confined to motion.

\begingroup
\subsubsection{Target-motion semantics}
\label{sec:stage1_semantics}

Source captions vary in coverage and detail. A single walking sequence, for example, can include both raising the arms and holding them overhead (Figure~\ref{fig:appendix_motion_captions}). To specify which movement X2 should perform next, we train a motion-to-text model~\cite{mg_motionllm} to caption short windows of X2 motion after retargeting. Each instruction describes the future configurations that the policy learns to predict from its current state. Appendix~\ref{app:motion_annotation} details the captioner, bilingual supervision, and temporal alignment.
\par\endgroup

\subsubsection{Intermediate training}
\label{sec:stage1_training}

\textbf{Kinematic action targets.} The motion data provide body configurations without torque or contact-dynamics labels. Action targets are the configuration sequence shifted forward by one time step. Each chunk contains the next $H$ whole-body configurations, each with 39 coordinates (31 joint angles, two gripper coordinates, and six root-pose coordinates).

\textbf{Motion objective.} In Figure~\ref{fig:motion_alignment}, the action expert receives the noisy chunk $A_t^\tau$ at flow time $\tau$ and generates the prediction $\widehat A_t$ by integrating the learned flow. Each sample conditions on the motion description $\ell$ and current state $s_t$, with image tokens masked. We freeze the vision encoder and jointly train the language model and action expert on the time-shifted configuration targets. The per-sample flow-matching loss $\mathcal{L}(\ell)$ averages the clipped squared errors between the predicted velocity $v_\tau$ and the target velocity $u_\tau$ over valid time steps and action channels.

\textbf{Counterfactual language objective.} To encourage the policy to use language, we rank predictions for the same motion under two instructions. The objective favors lower loss under the motion description $\ell$ than under an empty instruction ($\ell^-=\varnothing$). The mismatched-negative ablation in Table~\ref{tab:component_ablations} uses a nonempty instruction that conflicts with the target motion, such as ``retract the right arm'' for a clip in which the robot extends it. The two branches share the proprioceptive state, action targets, noise, flow time, and validity mask. The counterfactual loss is
\begin{equation}
  \mathcal{L}_{\mathrm{cf}}
  = \max\Bigl(
      -\log \sigma\bigl(\beta\,[\,\mathcal{L}(\ell^-) - \mathcal{L}(\ell)\,]\bigr),\;
      \delta
    \Bigr),
  \label{eq:cf}
\end{equation}
Here $\sigma$ is the logistic function, $\beta$ scales the loss gap, and $\delta$ sets the loss floor. The per-sample Stage~I objective is
\begin{equation}
  \mathcal{L}_{\mathrm{I}} = \mathcal{L}(\ell) + \lambda_{\mathrm{cf}}\,\mathcal{L}_{\mathrm{cf}},
  \label{eq:stage1}
\end{equation}
where $\lambda_{\mathrm{cf}}$ weights the counterfactual term. We average the objective over the training batch. Appendix~\ref{app:stage1_counterfactual} gives implementation details.

\textbf{Data augmentation and output interface.} Mirroring with consistent left/right relabeling and randomized root orientation augment the motion data. For drink retrieval, we adapt the action projections of the Stage~I checkpoint to the 19 upper-body coordinates of the arms, grippers, and waist. The full 39-dimensional interface also supports whole-body tasks (Table~\ref{tab:appendix_hardware}).

\subsection{Stage~II: Effective Supervision}
\label{sec:stage2}

Stage~II fine-tunes the motion-aligned checkpoint on task demonstrations (Figure~\ref{fig:effective_supervision}). It combines visual guidance, time--channel validity masks, and kinematic inputs with a Jacobian auxiliary loss.

\begin{figure}[t]
  \centering
  \includegraphics[width=\linewidth]{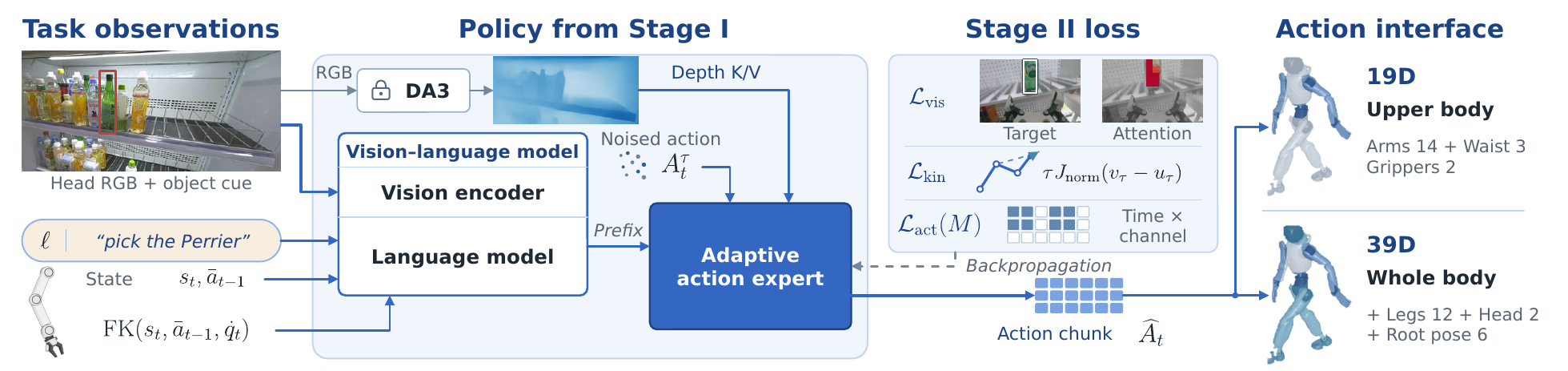}
  \caption{\textbf{Stage II: Effective supervision.} The policy receives head and wrist images, the instruction $\ell$, and robot state $s_t$. The diagram illustrates the target box in the head view. The adaptive action expert uses the vision--language prefix and separate keys and values from the frozen depth encoder to predict the action chunk $\widehat{A}_t$ through the 19-dimensional upper-body or 39-dimensional whole-body interface. The target-region attention loss $\mathcal L_{\mathrm{vis}}$ guides action queries toward the requested product and $\mathcal L_{\mathrm{act}}(M)$ uses valid time--channel pairs. The full-state upper-body configuration also uses forward-kinematics tokens and the Jacobian loss $\mathcal L_{\mathrm{kin}}$.}
  \label{fig:effective_supervision}
\end{figure}

\subsubsection{Visual relevance}
\label{sec:stage2_visual}

\begingroup\color{black}
A policy can fit demonstrated actions while attending to a neighboring bottle or to the shelf. Reaching for the requested product also requires estimating its depth relative to the gripper. We address these two problems with separate attention heads for target-region supervision and depth features~\cite{guidedvla}.

\textbf{Reference-image-guided object localization.}
On the physical X2, we locate the stock-keeping unit (SKU) specified by the instruction in the camera images. Several bottles may share a category, and multiple instances of the requested SKU may be visible. We map the instruction to a catalog entry and prompt SAM~3.1~\cite{sam3} with its category name, such as \emph{bottle}, to propose instance masks in each camera view. To identify the requested SKU, we compare the foreground of each candidate with registered reference photographs. An adapted DINOv3 ViT-L/16 encoder~\cite{dinov3} retains the native patch grid of each rectangular crop. For each foreground patch, we find its best cosine match in the other crop. The pair score combines the two directions, weighting each patch by its foreground coverage.

Each SKU takes the highest score across its reference views. We retain a candidate only if the requested SKU ranks first in the catalog and its score meets the acceptance threshold. We draw a tight box around each accepted mask. On recorded X2 images, these boxes define the target regions for attention supervision. During real-world deployment, the policy receives boxes from the online localizer. X-sim supplies ground-truth boxes directly. Appendix~\ref{app:reference_localization} describes matcher training on public product images, adaptation on robot crops, and evaluation on fixed proposals.

\textbf{Target-region supervision.} The object boxes in the annotated views define a set of target patches $\mathcal{T}(q)$ for each action query $q$. Let $\alpha^{(j)}_{h,q,k}$ be the attention probability from query $q$ to prefix key $k$ in head $h$ of layer $j$, and let $\bar{\alpha}^{(j)}_{q,k}$ be its mean over the selected heads $\mathcal{H}$. For samples with at least one target patch, we define the loss over guided layers and all action queries, including padded positions, as
\begin{equation}
  \mathcal{L}_{\mathrm{vis}}
  = -\,\mathbb{E}_{(j,q)}\Bigl[\log\max\!\Bigl(10^{-6},\textstyle\sum_{k\in\mathcal{T}(q)} \bar{\alpha}^{(j)}_{q,k}\Bigr)\Bigr].
  \label{eq:vis}
\end{equation}
Figure~\ref{fig:appendix_visual_guidance} in Appendix~\ref{app:visual_guidance} compares action-query attention in head and wrist views for ten retail SKUs.

\textbf{Depth features.} A frozen Depth Anything~3 (DA3) encoder~\cite{depthanything3} processes the head view. A learned convolution merges its features into 16 depth tokens per guided layer. These tokens supply keys and values to a separate set of attention heads. Prior work injects 3D information into the visual input~\cite{spatialvla}. Here the depth tokens enter the action expert directly.

\textbf{Initialization.} Both forms of guidance enter through an auxiliary attention path in layers~9--12 of the action expert. This path is initialized from the original projections and fused as $\tilde{\mathbf{h}} = \mathrm{Attn}(\mathbf{x}) + \mathbf{W}_{0}\,\mathrm{Attn}_{\mathrm{aux}}(\mathbf{x})$ for layer input $\mathbf{x}$. $\mathbf{W}_{0}$ is initialized to zero, so the fused attention output initially equals that of the original path.
See Appendix~\ref{app:visual_guidance} for implementation details.
\endgroup

\subsubsection{Temporal and action-channel validity masks}
\label{sec:stage2_masks}

A recording of a reach can miss an action sample or exhibit abrupt jumps in joint angles even when the motion is continuous. It may also contain arm commands but lack a target for a particular joint. These failures affect different axes of the action chunk $A_t \in \mathbb{R}^{H\times D}$. After repairing isolated frame drops, we mark which of the $H$ steps and which of the $D$ action channels are valid. The released Octo action heads likewise mask padded time steps and action dimensions~\cite{octo}.

\textbf{Frame interpolation and temporal masking.} When a frame is missing between two valid frames in a continuous motion, we interpolate the action target from the two neighboring records and insert it at the missing sampling time. This preserves the timing of the reach. When the recording stream is interrupted, we split the demonstration at the interruption. A chunk that extends past the segment end is padded with the last recorded action, and the temporal mask excludes those steps from the action and kinematic losses. Frames after recording resumes can start a new chunk. For both losses, an abnormal joint-angle change at the observation frame invalidates the chunk. A change above threshold at a future frame invalidates only that step.

\textbf{Action-channel mask.} For each chunk, we mark the action channels with available targets. For example, a recording that supplies arm commands but lacks a waist target can still supervise the arm joints. The channel mask is shared across the chunk.

\textbf{Masked action loss.} For sample $b$, let $m_{bk}$ denote the validity of step $k$ and $c_{bd}$ the availability of channel $d$, with one indicating a valid target. Their product gives $M_{bkd}=m_{bk}c_{bd}$. Let $e_{bkd}$ be the clipped squared error between the predicted and target flow velocities. In Stage~II, we compute the action loss as a weighted mean of the errors over valid time--channel pairs,
\begin{equation}
  \mathcal{L}_{\mathrm{act}}(M)
    = \frac{\sum_{b,k,d} w_{bkd} M_{bkd}\,e_{bkd}}
           {\max\!\left(1,\sum_{b,k,d} w_{bkd} M_{bkd}\right)} .
  \label{eq:masked_act}
\end{equation}
The temporal component of $w_{bkd}$ gives equal weight to the first 15 steps of each chunk and decays exponentially thereafter. The mask excludes padded steps and unavailable channels. Appendix~\ref{app:task_validity} gives the temporal schedule, the joint-discontinuity thresholds, and the validity rules for each loss.%

\subsubsection{Kinematic augmentation}
\label{sec:stage2_geometry}

\begingroup\color{black}
The policy predicts actions in joint space, whereas manipulation success depends critically on the end-effector pose in task space. The same angular error can affect this pose differently across joints and configurations. The masked action loss does not explicitly account for this sensitivity. On the input side, the backbone receives the proprioceptive state $s_t$ and the previously submitted command $\bar a_{t-1}$ as discretized text tokens. Quantization may obscure small variations in joint positions. The input lacks explicit task-space information, leaving the policy to learn the joint-to-task-space mapping implicitly.

\textbf{Kinematic input.} In our 19D upper-body action configuration, forward kinematics and the corresponding Jacobians map the current state $s_t$, the previously submitted command $\bar a_{t-1}$, and the measured joint velocities $\dot q_t$ to continuous task-space features: the hand poses, the hand poses of the previous command, the hand velocities, the relative pose of the two hands, and the elbow offsets. Separate linear projections produce four tokens per arm and one for the relative hand pose, for a total of nine prefix tokens (Table~\ref{tab:x2_kin_tokens}).

\textbf{Jacobian auxiliary loss.} During training, we map the action error into task space through the Jacobian $J$ of the hand and elbow features at the ground-truth joint positions $q^{\mathrm{gt}}$, normalized by the action and task scales $S_{\mathrm{act}}$ and $S_{\mathrm{task}}$. With $v_\tau$ the predicted velocity and $u_\tau$ the flow-matching target at flow time $\tau$,
\begin{equation}
  r_\tau = \tau\, J_{\mathrm{norm}}(q^{\mathrm{gt}})\,(v_\tau - u_\tau),
  \qquad J_{\mathrm{norm}} = S_{\mathrm{task}}^{-1} J\, S_{\mathrm{act}},
  \label{eq:task_residual}
\end{equation}
where $\tau(v_\tau-u_\tau)$ is the target minus the one-step action estimate $A_t^\tau-\tau v_\tau$ in normalized joint coordinates. In Figure~\ref{fig:effective_supervision}, $J_{\mathrm{norm}}$ abbreviates $J_{\mathrm{norm}}(q^{\mathrm{gt}})$. The kinematic loss is
\begin{equation}
  \mathcal{L}_{\mathrm{kin}} = \mathbb{E}_{w,j}\!\left[\min\{r_{\tau,j}^{2},c\}\right],
  \label{eq:kin_loss}
\end{equation}
where $c$ caps the loss. We average uniformly over the 16 components $j$ and apply the temporal weights in \S\ref{sec:stage2_masks} to valid steps with complete 19D targets.
See Appendix~\ref{app:kinematic_augmentation} for implementation details.

Table~\ref{tab:stage2_validity} specifies the weights and validity rules for the three terms in the Stage~II objective
\begin{equation}
  \mathcal{L}_{\mathrm{II}} = \mathcal{L}_{\mathrm{act}}(M)
    + \lambda_{\mathrm{vis}}\,\mathcal{L}_{\mathrm{vis}}
    + \lambda_{\mathrm{kin}}\,\mathcal{L}_{\mathrm{kin}}.
  \label{eq:stage2}
\end{equation}
\endgroup

\subsection{Stage~III: Deployment and Feedback Optimization}
\label{sec:stage3}

\begin{figure}[t]
  \centering
  \includegraphics[width=\linewidth]{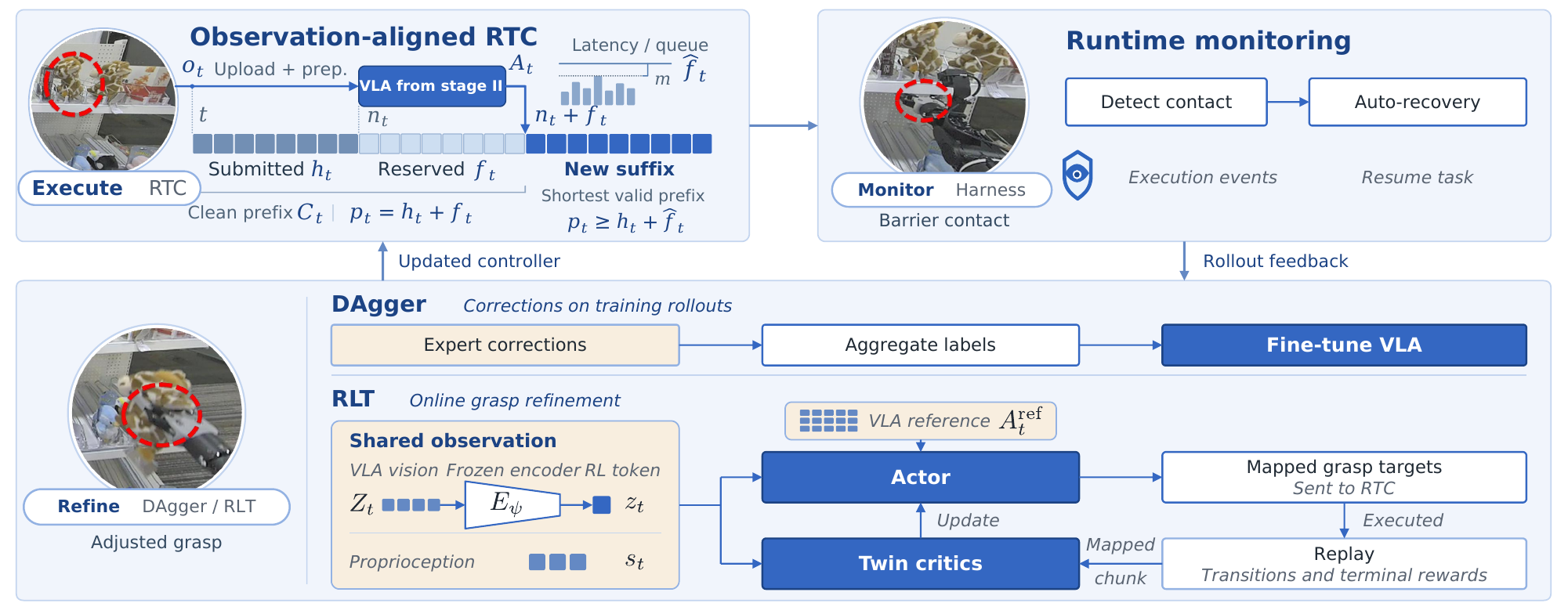}
  \caption{{\textbf{Stage III deployment and feedback.} RTC (upper left) pairs observation $o_t$ with the clean prefix $C_t$ of submitted and reserved commands. The VLA prediction $\widehat A_t$, labeled $A_t$ in the diagram, supplies the new suffix. The monitor (upper right) detects contact, triggers recovery, and resumes the task. In the DAgger row, expert interventions during training rollouts supply additional demonstrations for VLA fine-tuning. In the RLT row, a frozen encoder compresses the VLA's visual features into a token. The grasp expert uses this token to correct the VLA reference and supplies every new target to RTC. Executed chunks and terminal rewards enter replay to train the actor and twin critics.}}
  \label{fig:deployment_feedback}
\end{figure}
\par\endgroup

\begingroup\color{black}
\subsubsection[Observation-aligned RTC]{ Observation-aligned RTC}
\label{sec:stage3_execution}
With RTC~\cite{rtc}, X2 continues sending joint targets to its arm controllers while the inference computer receives and preprocesses images from the head and wrist cameras (Figure~\ref{fig:deployment_feedback}, upper left). We associate observation $o_t$ with command slot $t$ and start planning at slot $n_t$. A prefix drawn from the queue at $n_t$ would omit the targets that guided the arms during image transfer and preprocessing. We therefore start the clean prefix $C_t$ at $t$ and combine the submitted and reserved targets,
\begin{equation}
  \begin{aligned}
    C_t &= \bigl(\underbrace{\bar a_{t:n_t-1}}_{\text{submitted}},
                  \underbrace{\bar a_{n_t:n_t+f_t-1}}_{\text{reserved}}\bigr),\\
    h_t &= n_t-t, \qquad p_t=h_t+f_t .
  \end{aligned}
  \label{eq:rtc_aligned_prefix}
\end{equation}
The first $h_t$ targets cover the interval from the observation timestamp to the start of planning. The next $f_t$ targets are reserved for execution while the VLA computes a replacement suffix. In addition to this prefix, the VLA receives the instruction $\ell$, measured state $s_t$, and preceding submitted target $\bar a_{t-1}$. RTC training begins in Stage~III, where the VLA learns to predict the remaining suffix given a clean action prefix~\cite{ttrtc}.

The reserve adapts to recent inference latency and queue consumption. For inference $i$, let $L_i$ be the time from planning to publication of the candidate chunk, $\Delta$ the command period, and $k_i$ the number of queue steps consumed in that interval. With rounding tolerance $0\le\eta<1$, we estimate the required reserve in command steps as
\begin{equation}
  \begin{aligned}
    d_i &= \max\{0,\lceil L_i/\Delta-\eta\rceil,k_i\},\\
    \widehat f_t &= \max\left\{1,\max_{i\in\mathcal W_t} d_i+m\right\},
  \end{aligned}
\end{equation}
where $\mathcal W_t$ is a recent window, $m$ is a step margin, and $\lceil\cdot\rceil$ denotes the ceiling operator. RTC chooses the shortest supported $p_t\ge h_t+\widehat f_t$ that satisfies the training, inference-engine, queue, and chunk-horizon limits. It sets $f_t=p_t-h_t$ and begins the new suffix at $n_t+f_t$. Proportional--derivative controllers on both arms track the submitted joint targets at a fixed rate throughout inference. Appendix~\ref{app:rtc_timing} describes how X2 identifies slot $t$ and checks the reserved commands before switching plans.

\textbf{Runtime monitoring and recovery.}
The monitor checks the identity of the grasped product, compares commanded and measured gripper states, and detects contact from joint effort, hand motion, and posture.
During data collection, the system automatically enters DAgger mode when the monitor detects an anomaly. A human expert takes over, and the system records the correction.
During autonomous inference, the same anomaly triggers a switch from the task prompt to a recovery prompt. For example, sustained contact with the freezer barrier causes X2 to pause, open the gripper if needed, and retract (Figure~\ref{fig:deployment_feedback}, upper right). At the end of the recovery interval, the controller restores the original task prompt and the VLA resumes the retrieval. Any retry counts within the same customer request.
Changes to the prompt or control mode invalidate queued plans. Appendix~\ref{app:execution_details} describes the timing and execution logs.

\subsubsection[DAgger updates from expert corrections]{DAgger updates from expert corrections}
When X2 encounters the freezer barrier during data collection, the expert guides the gripper clear of the barrier and toward the requested bottle (Figure~\ref{fig:deployment_feedback}, DAgger row). At takeover, we record the task instruction, camera observations, and proprioceptive state. Throughout the intervention, we pair each expert command with the observation and state at which it was issued and mark the segment as expert-controlled. These segments provide supervised actions for states encountered during deployment~\cite{dagger,hgdagger,sirius}.
After each round of data collection, we aggregate the new expert corrections with the original demonstrations and all previously collected corrections. We then fine-tune the VLA using the Stage~II objective and action-validity masks. In subsequent tests, the updated VLA supplies action chunks to the same RTC controller (Figure~\ref{fig:deployment_feedback}). Appendix~\ref{app:dagger_segments} details the correction segments and update schedule.

\subsubsection[RLT expert takeover during grasping]{RLT expert takeover during grasping}
Once the open gripper reaches grasp height, the learned expert supplies every new command until retraction begins (Figure~\ref{fig:deployment_feedback}, lower panel). We train an autoencoder offline to reconstruct the frozen VLA's visual features $Z_t$~\cite{rl_token}, then freeze its encoder $E_\psi$. The RL token $z_t=E_\psi(Z_t)$, proprioception, and joint velocity form the observation $x_t$ shared by the expert and twin critics. The expert adds a residual to the VLA reference $A_t^{\mathrm{ref}}$ to form $U_t$.

Before RTC executes the chunk, $\mathcal P_t$ bounds the physical residual $r$ and limits its first and second differences to per-channel bounds $b_1$ and $b_2$. Ramping the residual up at takeover and down as the VLA resumes control suppresses command jumps.

The twin critics learn from executed action chunks~\cite{smoothrl}. We assign a terminal reward for successful grasp and extraction. Each transition stores $x_t$, the VLA reference, the executed chunk, and the number $k$ of commands executed from it. For a nonterminal transition, the critics bootstrap from the next observation and reference with discount $\gamma^k$, a terminal transition has zero bootstrap weight. The actor is updated only on transitions recorded while the expert is in control, and the VLA and token encoder stay frozen, slowly updated target critics supply the bootstrap value. For a replay minibatch $\mathcal B$, the expert minimizes
\begin{equation}
  \begin{aligned}
    \mathcal L_{\mathrm{actor}}
      ={}&-\alpha\,\mathbb E_{\mathcal B}[Q_1(x_t,\mathcal P_t(U_t))]
           +\lambda_{\mathrm{ref}}\mathcal L_{\mathrm{ref}} \\
        &+\tfrac{\lambda_s}{2}\Big[
             \rho\!\left(\tfrac{\Delta r}{b_1}\right)
            +\rho\!\left(\tfrac{\Delta^2 r}{b_2}\right)\Big]
          +\lambda_j\,\rho\!\left(\tfrac{\Delta^3 r}{b_2}\right).
  \end{aligned}
  \label{eq:rlt_objective}
\end{equation}
$Q_1$ is the first critic. $\mathcal L_{\mathrm{ref}}$ measures the mean squared deviation of the actor proposal from the VLA reference in normalized coordinates. The coefficients $\alpha$ and $\lambda_{\mathrm{ref}}$ weight the critic and reference terms. The optional penalties apply the mean smooth $L_1$ loss $\rho$ to successive differences of the physical residual before projection~\cite{smoothrl}. The scale $b_2$ applies to both second and third differences. Setting $\lambda_s=\lambda_j=0$ removes all three penalties while retaining the execution bounds.
\par\endgroup

\section{Experiments}
\label{sec:experiments}

We evaluate closed-loop drink retrieval in X-sim. Whenever a configuration uses a target box, X-sim overlays the ground-truth bounding box of the requested bottle on the image. X2 has 60\,s of simulation time, including recovery and retries, to grasp the requested bottle, withdraw it completely from the freezer, and hold it steady. We report the retrieval success rate (SR), instruction following (IF), and mean completion time on successful trials. IF is the percentage of trials in which X2 selects the requested drink on its first attempt. Appendix~\ref{app:task_suite} describes the task and scenes, and Appendix~\ref{app:evaluation} defines the scoring protocol. We run the component ablations on $\pi_{0.5}$~\cite{pi05} and evaluate the four cumulative configurations on two additional backbones, GR00T~N1.7~\cite{groot_n17} and LingBot-VLA~2.0~\cite{lingbot_v2}. Section~\ref{sec:retail_deployment} reports real customer orders separately.

\subsection{Simulator}
\label{sec:simulator}

We built \textbf{X-sim} to evaluate the fixed-base AgiBot X2 in a reconstructed retail kiosk (Appendix~\ref{sec:hardware_setup}). We model each bottle as a free rigid body with product-specific mass, inertia, and collision geometry. The freezer has 21 lanes across three shelves. In each lane, a spring-loaded pusher advances bottles toward a front stop, and wire guides on either side deflect under contact. MuJoCo~\cite{todorov2012mujoco} resolves contacts among the gripper fingers, bottles, and shelf components in 2\,ms steps. The controller tracks 19 upper-body targets at 30\,Hz, and the policy replans at 2\,Hz using RGB images and feedback from the joints and grippers. If an off-center grasp shifts or tilts a bottle, the next attempt starts from the resulting scene. Appendix~\ref{app:simulation} gives further simulation settings.

\textbf{Rendering.} We represent the static surroundings with 3D Gaussian splatting~\cite{kerbl2023gaussians}. Three.js and Spark depth-test the splats against the cabinet, robot, and bottle meshes. We render the head and both wrist views from the same MuJoCo state using rectified head-camera intrinsics and wrist-camera hand--eye calibrations.

\textbf{Real-to-sim alignment.} We replay recorded X2 commands to calibrate the arm servos, waist response, and base placement. Figure~\ref{fig:sim_dynamics} shows the closest match among six calibration replays, measured by mean absolute errors in joint angles and gripper openings. Figure~\ref{fig:sim_retrieval} in Appendix~\ref{app:sim_replay} shows the corresponding camera views.

\noindent\begin{minipage}{\linewidth}
  \small
  \centering
  \includegraphics[width=\linewidth]{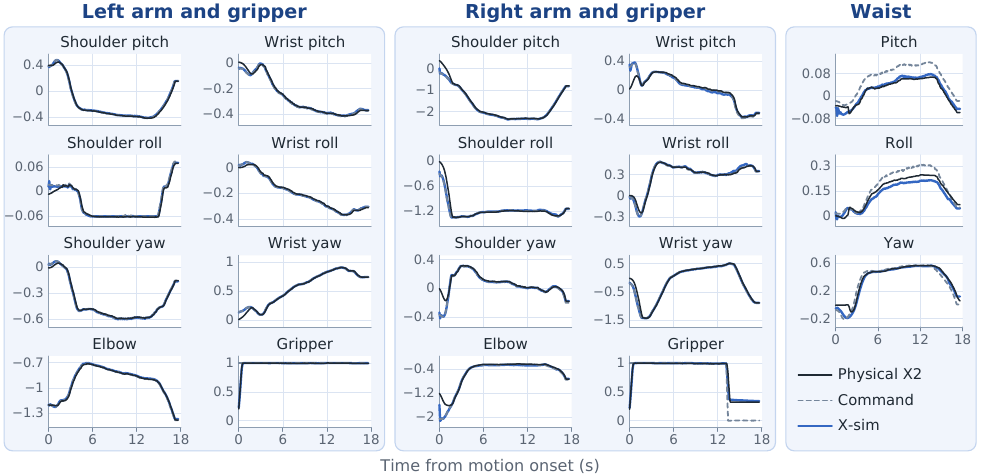}
  \captionof{figure}{\textbf{Open-loop replay across all 19 state coordinates.} We replay the commands (dashed) recorded as X2 grasps a bottle of Nongfu Spring water. Solid lines show 17 joint angles (rad) and two normalized gripper openings on the physical X2 (black) and in X-sim (blue).}
  \label{fig:sim_dynamics}
\end{minipage}\par

\Needspace{10\baselineskip}
\subsection{Component Ablations}
\label{sec:component_ablations}

\begingroup
\setlength{\parskip}{4pt plus 1pt minus 1pt}
With $\pi_{0.5}$, XMan-VLA retrieves the requested bottle in 98 of 100 X-sim trials, up from 40 with direct fine-tuning. Mean completion time on successful trials falls from 24.0 to 12.6\,s. Figure~\ref{fig:staged_ablation} traces the cumulative gains. Blocks~B--D of Table~\ref{tab:component_ablations} isolate individual design choices within each stage.

\textbf{Motion alignment.} Stage~I raises retrieval success by 15 percentage points and IF by 17 (A0 to A1). With Stages~II and III fixed, the gains are identical, from 83\% to 98\% success and from 82\% to 99\% IF (Block~B). The gain persists when the later stages include expert corrections.

On the same trajectories, replacing the source captions with descriptions of the retargeted X2 motion raises success from 92\% to 98\%. Adding the counterfactual loss (Eq.~\eqref{eq:cf}) with an empty negative instruction raises success from 85\% to 98\% and IF from 91\% to 99\%. A mismatched negative yields 95\% success and 97\% IF. Language supervision during motion training helps X2 select the requested drink on its first attempt.

\textbf{Effective supervision.} Stage~II yields the largest gain in IF, from 59\% to 90\% (A1 to A2). In the cumulative experiment (Figure~\ref{fig:staged_ablation}), adding the target-region attention loss (Eq.~\eqref{eq:vis}) to A1 raises IF by 20 percentage points (59\% to 79\%). Block~C of Table~\ref{tab:component_ablations} uses a different baseline. With all other A3 components fixed, including the ground-truth box overlay, adding the loss raises IF by 21 points (78\% to 99\%) and retrieval success from 75\% to 98\%. Keeping the loss but removing the overlay yields 83\% IF.

DA3 depth features improve success by 6 points in Block~C. Left--right augmentation and zero initialization of the fusion matrix each add 4 percentage points in separate comparisons. Success reaches 98\% with time--channel masking, 96\% with whole-frame rejection, and 90\% without anomaly filtering. Retaining valid joint targets helps even when other channels in the same frame are missing.

Kinematic inputs and the Jacobian loss together reduce hand-position MSE by about 25\% on both open-loop datasets (Table~\ref{tab:x2_kin_open_loop}). In X-sim, mean completion time rises from 12.6\,s to 14.5\,s without kinematic inputs and to 14.3\,s without the Jacobian loss. Stage~II thus improves both target selection and the precision of the predicted hand motion.

\textbf{Execution and feedback.} At A2, X2 selects the requested drink on its first attempt in 90 of 100 trials and completes 72 retrievals. At least 18 trials therefore end in failure despite a correct first selection. At A3, 98 retrievals succeed, leaving at most two such failures. These are bounds because a retry can correct an initial selection error (Appendix~\ref{app:evaluation}).

\endgroup
\noindent\begin{minipage}{\linewidth}
  \centering
  \includegraphics[width=\linewidth]{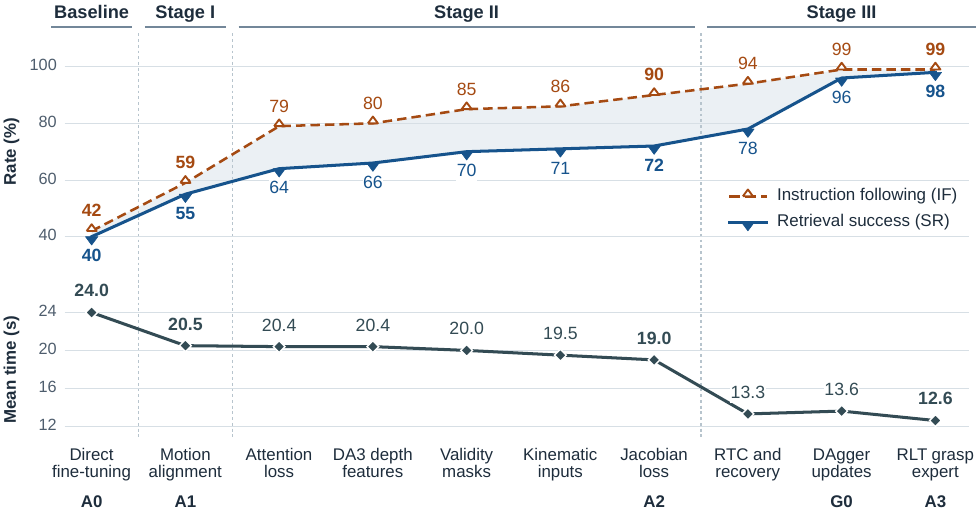}
  \captionof{figure}{\textbf{Cumulative gains in drink retrieval.} A1 introduces motion alignment before task fine-tuning. Subsequent points add the indicated components. Shading shows the difference between the two rates. Mean time includes retries on successful trials. IDs refer to Table~\ref{tab:component_ablations}.}
  \label{fig:staged_ablation}
\end{minipage}\par
\clearpage

\begin{table}[!htbp]
  \centering
  \caption{\textbf{Component ablations of the three-stage recipe.}
  We evaluate $\pi_{0.5}$~\cite{pi05} in X-sim. All box overlays use ground-truth coordinates. Ref. identifies the comparison baseline.}
  \label{tab:component_ablations}
  \begingroup
  \fontsize{9}{10.6}\selectfont
  \setlength{\tabcolsep}{3.0pt}
  \renewcommand{\arraystretch}{1.20}
  \begin{tabularx}{\linewidth}{>{\raggedright\arraybackslash}Xcccc}
    \toprule
    \textbf{Configuration / component variant} & \textbf{Ref.} & \textbf{Success rate (\%)} $\uparrow$ & \textbf{IF (\%)} $\uparrow$ & \textbf{Time (s)} $\downarrow$ \\
    \midrule
    \rowcolor{tablegray}\multicolumn{5}{l}{\textbf{A. Staged construction}} \\
    \AblationRow{A0: Direct task fine-tuning}{--}[40 & 42 & 24.0]
    \AblationRow{A1: Stage I motion alignment followed by task fine-tuning}{A0}[55 & 59 & 20.5]
    \AblationRow{A2: Stage I motion alignment followed by Stage II effective supervision}{A1}[72 & 90 & 19.0]
    \rowcolor{tableblue}
    \AblationRow{\textbf{A3:} A2 + Stage III execution / recovery / DAgger / RLT (\textbf{XMan-VLA})}{A2}[98 & 99 & 12.6]
    \midrule
    \rowcolor{tablegray}\multicolumn{5}{l}{\textbf{B. Stage I: motion alignment} \quad (other components fixed to A3)} \\
    \AblationRow{No intermediate motion training}{A3}[83 & 82 & 16.1]
    \AblationRow{Original captions instead of target-motion annotation}{A3}[92 & 95 & 14.2]
    \AblationRow{Without counterfactual language loss ($\lambda_{\rm cf}=0$)}{A3}[85 & 91 & 15.7]
    \AblationRow{Counterfactual loss with a mismatched negative instruction}{A3}[95 & 97 & 13.4]
    \midrule
    \rowcolor{tablegray}\multicolumn{5}{l}{\textbf{C. Stage II: effective supervision} \quad (other components fixed to A3)} \\
    \AblationRow{Without the ground-truth box overlay}{A3}[81 & 83 & 13.1]
    \AblationRow{Without target-region attention loss}{A3}[75 & 78 & 13.2]
    \AblationRow{Without left--right augmentation (random swap)}{A3}[94 & 97 & 12.9]
    \AblationRow{Without DA3 depth features}{A3}[92 & 95 & 13.0]
    \AblationRow{Whole-frame rejection instead of time--channel masking}{A3}[96 & 98 & 12.7]
    \AblationRow{Without optional anomaly filtering / validity masks}{A3}[90 & 94 & 13.1]
    \AblationRow{Without additional kinematic conditioning}{A3}[93 & 96 & 14.5]
    \AblationRow{Without Jacobian-based geometric loss}{A3}[95 & 96 & 14.3]
    \AblationRow{Random fusion initialization instead of zero initialization}{A3}[94 & 96 & 12.7]
    \midrule
    \rowcolor{tablegray}\multicolumn{5}{l}{\textbf{D. Stage III: execution, deployment feedback, and critical-phase RLT}} \\
    \AblationRow{Without conditioning on the preceding command}{A3}[96 & 98 & 13.6]
    \AblationRow{Synchronous chunk execution instead of observation-aligned RTC}{A3}[97 & 98 & 18.3]
    \AblationRow{Asynchronous merge instead of observation-aligned RTC}{A3}[97 & 98 & 14.5]
    \AblationRow{Without runtime monitoring and recovery}{A3}[92 & 96 & 12.0]
    \AblationRow{Without DAgger updates from deployment experience}{A3}[83 & 89 & 12.3]
    \addlinespace[3pt]
    \AblationRow{G0: A3 without RLT (VLA grasps)}{A3}[96 & 99 & 13.6]
    \rowcolor{tableblue}\AblationRow{\textbf{G1: A3, RLT actor takeover}}{G0}[98 & 99 & 12.6]
    \AblationRow{Without first-, second-, and third-order residual penalties}{G1}[97 & 99 & 13.2]
    \bottomrule
  \end{tabularx}
  \par\vspace{4pt}
  \begin{minipage}{\linewidth}
    \fontsize{8}{9.6}\selectfont
    \textbf{Success rate} measures retrieval of the requested drink within 60\,s of simulation time.
    \textbf{Instruction following (IF)} is the percentage of trials in which X2 selects the requested drink on its first attempt.
    \textbf{Time} is the mean duration of successful trials, including recovery and retries.
    G0 and G1 use the same grasp-phase entry criterion. G1 corresponds to A3.
  \end{minipage}
  \endgroup
\end{table}

Adding RTC and recovery to A2 cuts mean completion time from 19.0 to 13.3\,s (Figure~\ref{fig:staged_ablation}). Block~D compares execution schemes with the other A3 components fixed. All three schemes achieve 97--98\% success, while observation-aligned RTC saves 5.7\,s over synchronous execution and 1.9\,s over asynchronous merging. Conditioning on the preceding command reduces mean time under RTC from 13.6 to 12.6\,s.

In the cumulative comparison (Figure~\ref{fig:staged_ablation}), adding DAgger to RTC and recovery raises success from 78\% to 96\% (G0), an 18-point gain with VLA grasp control. With RLT grasp control, removing DAgger from A3 lowers success from 98\% to 83\%, a 15-point drop (Table~\ref{tab:component_ablations}, Block~D). Removing monitoring and recovery from A3 lowers success to 92\%.

Switching from VLA (G0) to RLT (G1) grasp control raises success from 96\% to 98\% and reduces mean completion time from 13.6 to 12.6\,s. Without the first-, second-, and third-order residual penalties, success falls to 97\% and mean time rises to 13.2\,s. IF is 99\% in all three configurations.

Building on the motion prior learned in Stage~I, Stage~II contributes the largest gain in IF (31 percentage points). Stage~III contributes the largest gain in retrieval success (26 points) and the largest time saving (6.4\,s).
\clearpage

\begingroup
\setlength{\parskip}{4pt plus 1pt minus 1pt}
\setlength{\intextsep}{7pt plus 2pt minus 2pt}
\subsection{Modular Adaptation Across VLA Backbones}
\label{sec:baseline_comparison}

On all three VLA backbones, each stage of XMan-VLA raises retrieval success and IF while reducing mean completion time on successful trials (Table~\ref{tab:benchmark_comparison}). All configurations share the original X2 demonstrations, and A3 also uses expert corrections. From A0 to A3, retrieval success increases by 55 percentage points on LingBot-VLA~2.0 and by 58 points on both GR00T~N1.7 and $\pi_{0.5}$. Successful retrievals take 9.5--11.9\,s less on average.

\begin{table}[!htbp]
  \centering
  \caption{\textbf{Drink retrieval in X-sim across three VLA backbones.}
  A0 uses direct fine-tuning. A1 adds motion alignment before fine-tuning, A2 adds effective supervision, and A3 adds execution and feedback. All box overlays use ground-truth coordinates.}
  \label{tab:benchmark_comparison}
  \begingroup
  \fontsize{9}{10.6}\selectfont
  \setlength{\tabcolsep}{5pt}
  \renewcommand{\arraystretch}{1.25}
  \ExplSyntaxOn
  \cs_set:Npn \StageMetric #1#2#3#4
    {
      \makebox[\int_compare:nNnTF {#3} = {3} {17pt}{10pt}][r]
        {#4 \clist_item:nn {#1}{#3}}
      \hspace{3pt}
      \makebox[\int_compare:nNnTF {#3} = {3} {25pt}{21pt}][l]
        {
          \tl_if_blank:nF {#2}
            {
              \fontsize{8}{9}\selectfont\color[HTML]{455E73}
              \fp_set:Nn \l_tmpa_fp {\clist_item:nn {#1}{#3} - \clist_item:nn {#2}{#3}}
              $(\fp_compare:nNnT {\l_tmpa_fp} > {0} {+}\fp_to_decimal:N \l_tmpa_fp)$
            }
        }
    }
  \ExplSyntaxOff
  \newcommand{\StageScores}[3][]{%
    \StageMetric{#2}{#3}{1}{#1} & \StageMetric{#2}{#3}{2}{#1} & \StageMetric{#2}{#3}{3}{#1}}
  \newcommand{\BackboneBlock}[6]{%
    #1 & A0 & Direct fine-tuning & \StageScores{#2}{} \\
       & A1 & Stage~I + task fine-tuning & \StageScores{#3}{#2} \\
       & A2 & Stages~I--II       & \StageScores{#4}{#3} \\
    \rowcolor{tableblue}
       & A3 & Stages~I--III#6    & \StageScores[\bfseries]{#5}{#4} \\}
  \begin{tabularx}{\linewidth}{l l >{\raggedright\arraybackslash}X c >{\centering\arraybackslash}p{55pt} >{\centering\arraybackslash}p{62pt}}
    \toprule
    \textbf{VLA backbone} & \multicolumn{2}{l}{\textbf{Configuration}} &
    \textbf{Success rate (\%)} $\uparrow$ &
    \textbf{IF (\%)} $\uparrow$ &
    \textbf{Time (s)} $\downarrow$ \\
    \midrule
    \BackboneBlock{LingBot-VLA~2.0~\cite{lingbot_v2}}
      {41,42,26.0}{53,57,23.3}{73,91,21.5}{96,97,14.1}{}
    \midrule
    \BackboneBlock{GR00T~N1.7~\cite{groot_n17}}
      {37,40,23.8}{52,56,23.5}{70,90,22.0}{95,96,14.3}{}
    \midrule
    \BackboneBlock{$\pi_{0.5}$~\cite{pi05}}
      {40,42,24.0}{55,59,20.5}{72,90,19.0}{98,99,12.6}{ (\textbf{XMan-VLA})}
    \bottomrule
  \end{tabularx}
  \par\vspace{4pt}
  \begin{minipage}{\linewidth}
    \fontsize{8}{9.6}\selectfont
    Each configuration uses 100 trials. Parentheses show changes from the preceding row for the same backbone, in percentage points for the two rates and seconds for mean completion time on successful trials.
  \end{minipage}
  \endgroup
\end{table}

\textbf{Motion alignment.} The directly fine-tuned policies differ by four percentage points in retrieval success (37--41\%). For each backbone, training on X2 motion before task fine-tuning raises success by 12--15 points and IF by 15--17 points.

\textbf{Target selection.} The supervision in Stage~II improves IF by 34 percentage points on both LingBot-VLA and GR00T and by 31 points on $\pi_{0.5}$. For every backbone, more than half of the total gain in IF occurs at this stage. X2 now selects the requested drink on its first attempt in 90--91 of 100 trials.

\textbf{Task completion.} After Stage~II, retrieval success trails IF by 18--20 percentage points. Stage~III narrows this gap to one point on every backbone. Execution and feedback yield the largest increase in retrieval success (23--26 points) and the largest reduction in mean completion time (6.4--7.7\,s) for all three policies. The corresponding IF gains are 6, 6, and 9 points for LingBot-VLA, GR00T, and $\pi_{0.5}$, respectively.

\subsection{Deployment Across Retail Settings}
\label{sec:retail_deployment}

On the physical X2, SAM~3.1 proposes object masks and the DINOv3 matcher identifies the requested SKU online (Appendix~\ref{app:reference_localization}). We deploy X2 at retail sites with freezers and open shelves of different sizes (Figure~\ref{fig:retail_grasp_demo}). X2 lifts a bottle over the freezer rail or reaches between shelf dividers to pull out a carton.

At commercial kiosks in more than four cities in China, we track each drink order from the customer's menu selection to delivery. Automatic retries count toward the same order.
\par\endgroup

\section{Conclusion}
\label{sec:conclusion}

XMan-VLA adapts pretrained VLAs for autonomous drink service on the AgiBot X2. In X-sim, training on X2 motion before task fine-tuning improved retrieval across all three backbones. Task supervision yielded the largest gains in selecting the requested drink on the first attempt. Once X2 reaches for the bottle, it can detect sustained contact with the freezer rail, retract, and try again. Real-time control, recovery, and learning from interaction together narrowed the gap between first-attempt selection accuracy and retrieval success from 18--20 percentage points to one. At commercial kiosks, X2 \textbf{fulfilled 98\% of more than 10,000 customer orders without operator intervention}.

\clearpage
\appendix
\begingroup
\normalfont\color{black}
\colorlet{reportheadertext}{black}
\renewcommand{\agiblue}[1]{{\bfseries\color{black}#1}}
\hypersetup{allcolors=black}
\raggedbottom
\setlength{\parskip}{4pt plus 1pt minus 1pt}
\setlength{\intextsep}{7pt plus 2pt minus 2pt}
\setlength{\abovecaptionskip}{4pt}
\makeatletter
\setlength{\@neuripsabovecaptionskip}{\abovecaptionskip}
\pretocmd{\@makecaption}{\small}{}{}
\makeatother

\section{Task Definition}
\label{app:task_suite}

\subsection{Drink retrieval in X-sim}
\label{app:task_freezer}
\begingroup
In X-sim, each instruction identifies a specific product (SKU) among the drinks on a freezer shelf. X2 has 60\,s of simulation time to grasp the requested bottle, retract until the entire bottle clears the front of the freezer, and hold it steady outside the cabinet. Appendix~\ref{app:evaluation} defines the metrics for Tables~\ref{tab:component_ablations} and~\ref{tab:benchmark_comparison}.
\endgroup

\subsection{Simulation settings}
\label{app:simulation}
\begingroup
X-sim advances the physics in 2\,ms steps. The cameras and controller update at 30\,Hz, and the policy replans at 2\,Hz. For Tables~\ref{tab:component_ablations} and~\ref{tab:benchmark_comparison}, X-sim supplies ground-truth bounding boxes whenever the policy uses a box overlay. The online localization pipeline runs only on the physical X2. In a separate checkpoint study, we used 100 scenes covering seven drink categories, with 50 targets on each of the upper and middle shelves. Those runs used ground-truth target boxes, a deployment-format instruction, an empty subtask, and RTC with ten denoising steps per prediction. They scored IF at the first stable grasp. Tables~\ref{tab:component_ablations} and~\ref{tab:benchmark_comparison} score drink selection on the first attempt (Appendix~\ref{app:evaluation}).
\endgroup

\subsection{Real-to-sim replay}
\label{app:sim_replay}
\begingroup
We reproduce the recorded upper-shelf layout and replay the commands sent to the physical X2. For each recorded frame, we select the simulated frame closest in elapsed time since motion onset. Figures~\ref{fig:sim_dynamics} and~\ref{fig:sim_retrieval} show the trajectories and camera views from the same open-loop replay.
\endgroup

\medskip
\noindent\begin{minipage}{\linewidth}
  \small
  \centering
  \includegraphics[width=\linewidth]{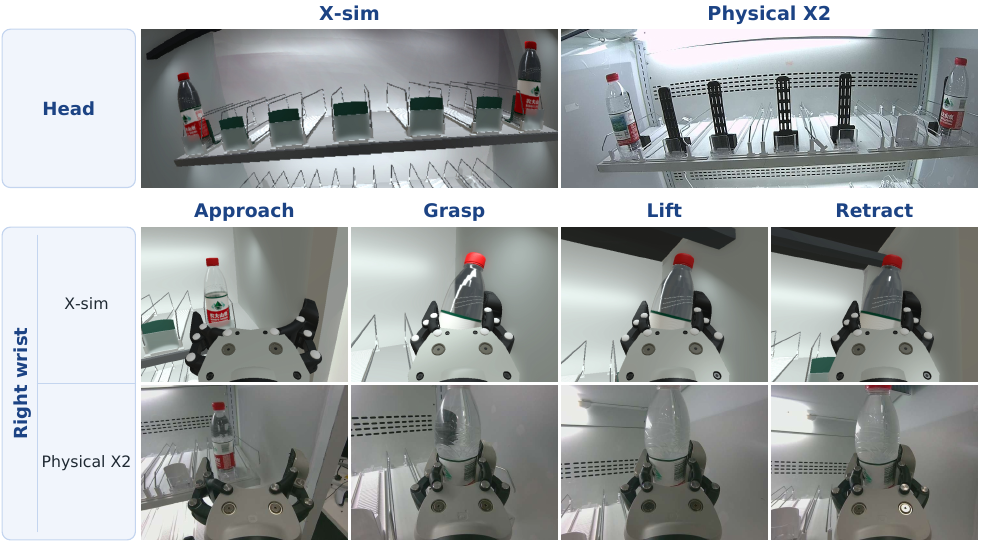}
  \captionof{figure}{\textbf{Retrieving the rightmost 550\,mL bottle of Nongfu Spring water.} The top row compares the head views during approach. The right wrist views show approach, grasp, lift, and retraction in X-sim (middle) and on the physical X2 (bottom). Among six calibration replays, this example had the lowest mean absolute errors for both joint angles and gripper openings.}
  \label{fig:sim_retrieval}
\end{minipage}\par\medskip

\subsection{Task demonstrations}
\label{app:task_data}
\begingroup
The demonstrations cover reaching, grasping, extraction, and delivery. Figure~\ref{fig:retail_grasp_demo} shows how the approach and grasp vary across products. We use the demonstrations for Stage~II task adaptation and add expert corrections from policy rollouts in Stage~III (Appendix~\ref{app:dagger_segments}).
\endgroup

\Needspace{7\baselineskip}
\section{Hardware Setup}
\label{sec:hardware_setup}

\subsection{Robot and inference hardware}
\begingroup
We use an AgiBot Lingxi X2 ultra humanoid with an omniPicker gripper on each arm.
The head-mounted stereo fisheye camera captures RGB images at $2064\times1552$ pixels per eye. The Gemini~305 camera on each wrist captures RGB images at $640\times480$ pixels.
In the retail deployment, an external GPU workstation processes the camera images and runs the policy. The arm controllers track the submitted joint targets using proportional--derivative control. X-sim models the same X2 configuration for the controlled trials.
\endgroup

\subsection{Visual and proprioceptive inputs}
\begingroup
The policy receives three $224\times224$ RGB images per observation, one from the head and one from each wrist. Training recordings include both views of the stereo head camera. We normally use the right view and substitute a horizontally flipped left view for mirrored samples (Appendix~\ref{app:task_validity}). The frozen Depth Anything~3 encoder processes the selected head view. The measured state $s_t$ describes the robot's configuration, while $\bar a_{t-1}$ records the preceding joint target. Appendix~\ref{app:rtc_timing} explains how we align each observation with the command history.
\endgroup

\subsection{Action interfaces}
\begingroup
Stage~I represents whole-body motion with 39 coordinates. For drink retrieval, the policy predicts 19 upper-body targets per step (Table~\ref{tab:appendix_hardware}). The controller applies joint and gripper limits before sending targets at 30\,Hz (Table~\ref{tab:rtc_deployment}).
\endgroup

\begin{table}[!htb]
  \begin{small}
  \centering
  \renewcommand{\arraystretch}{1.14}
  \caption{\textbf{X2 action coordinates.} The upper-body interface follows the order shown in the first three rows.}
  \label{tab:appendix_hardware}
  \begin{tabularx}{\linewidth}{@{}lcl>{\raggedright\arraybackslash}X@{}}
    \toprule
    Component & Width & Interface & Coordinates \\
    \midrule
    Left arm and gripper  & 8 & Both & Seven arm joint angles and one gripper target \\
    Right arm and gripper & 8 & Both & Seven arm joint angles and one gripper target \\
    Waist                 & 3 & Both & Yaw, pitch, roll \\
    \midrule
    Legs                  & 12 & Whole body & Six joint angles per leg \\
    Head                  & 2 & Whole body & Yaw and pitch \\
    Root pose             & 6 & Whole body & Three position and three orientation coordinates \\
    \bottomrule
  \end{tabularx}
  \end{small}
\end{table}

\Needspace{7\baselineskip}
\section{Evaluation Protocol and Metrics}
\label{app:evaluation}

\subsection{X-sim trials}
\begingroup
Each configuration in Tables~\ref{tab:component_ablations} and~\ref{tab:benchmark_comparison} uses 100 closed-loop trials. X2 acts autonomously throughout each trial. Automatic recovery and retries count toward the 60\,s budget in Appendix~\ref{app:task_freezer} and proceed without resetting the scene. Section~\ref{sec:retail_deployment} reports real customer orders separately.
\endgroup

\subsection{Task success and instruction following}
\begingroup
\textbf{Retrieval success.} X2 must first hold the requested bottle steadily for 3\,s, retract the grasping hand, and maintain the grasp for 1\,s after retraction. X-sim then verifies extraction over a separate 1\,s interval. Throughout this interval, the entire bottle must clear the front plane of the freezer (clearance $\geq 0$\,mm), remain free of shelf contact, and stay in contact with both fingers of the grasping hand. The bottle's linear speed must remain at or below $0.15$\,m/s. If any condition lapses, the verification timer resets.
\endgroup

\begingroup
Let $y_i=1$ if X2 completes the grasp, retraction, and extraction verification within the time limit and $y_i=0$ otherwise. Over $N$ trials, the success rate is
\begin{equation}
  \mathrm{SR} = \frac{1}{N}\sum_{i=1}^{N} y_i.
  \label{eq:appendix_success}
\end{equation}
\endgroup

\Needspace{6\baselineskip}
\begingroup
\textbf{Instruction following.} In trial $i$, we set $c_i=1$ if X2 selects the drink specified by the instruction on its first attempt and $c_i=0$ otherwise. Over all $N$ trials,
\begin{equation}
  \mathrm{IF} = \frac{1}{N}\sum_{i=1}^{N}c_i.
  \label{eq:appendix_if}
\end{equation}
Retries leave $c_i$ unchanged. If X2 selects the wrong drink on its first attempt but retrieves the requested drink on a retry, $c_i=0$ and $y_i=1$. If X2 selects the correct drink on its first attempt but fails to extract it before timeout, $c_i=1$ and $y_i=0$. We report both rates as percentages.
\endgroup

\subsection{Completion time}
\begingroup
For successful trials $\mathcal S=\{i:y_i=1\}$, we measure simulation time from trial start ($t_i^{\mathrm{start}}$) to the end of the extraction verification interval ($t_i^{\mathrm{end}}$). We report the mean
\begin{equation}
  \overline T = \frac{1}{|\mathcal S|}
  \sum_{i\in\mathcal S}\left(t_i^{\mathrm{end}}-t_i^{\mathrm{start}}\right).
  \label{eq:appendix_time}
\end{equation}
The interval includes motion, recovery, retries, and the final verification. We average over each configuration's own successful trials. Completion time is undefined when no trial succeeds.
\endgroup

\subsection{Baseline and ablation controls}
\label{app:comparison_protocol}
\begingroup
The policies in Tables~\ref{tab:component_ablations} and~\ref{tab:benchmark_comparison} share the task demonstrations, simulated X2 model, task definition, and evaluation protocol. A0 and A1 use the same task fine-tuning objective. A0 starts from $\theta_0$ and A1 from $\theta_{\mathrm{I}}$ (Eq.~\eqref{eq:adaptation}). A2 starts from $\theta_{\mathrm{I}}$ and uses the Stage~II objective. A3 adds RTC training and execution, recovery, DAgger updates, and RLT grasp control.
\endgroup

\begingroup
G0 and G1 use the same criterion for entering the grasp phase. The VLA controls grasping in G0, and the RLT actor takes over in G1 (A3). We compute end-to-end success over all trials.
\endgroup

\Needspace{7\baselineskip}
\section{Training and Deployment Reproducibility}
\label{app:reproducibility}

\subsection{Training stages and checkpoint handoff}
\label{app:training_details}
\begingroup
\textbf{Training data.} The 300-hour motion corpus in Figure~\ref{fig:appendix_training_data} comprises 250 hours of human motion, 30 of cross-embodiment motion, and 20 of simulated motion. The 40 hours of task data comprise 30 hours of demonstrations for Stage~II and about 10 hours of expert corrections retained from 20 hours of DAgger rollouts for Stage~III (Appendix~\ref{app:dagger_segments}).
\endgroup

\begingroup
\textbf{Checkpoint handoff.} Stage~II continues from the final Stage~I checkpoint (Table~\ref{tab:appendix_training}). We adapt the action projections to the 19 upper-body coordinates in Table~\ref{tab:appendix_hardware} and fine-tune the full VLA, including its vision encoder. The separate DA3 feature extractor stays frozen. In Stage~III, DAgger fine-tuning starts from the Stage~II policy and updates all VLA parameters. Online RLT updates train the actor and twin critics with the VLA frozen (Appendix~\ref{app:rlt_replay}).
\endgroup

\begin{table}[!htb]
  \begin{small}
  \centering
  \renewcommand{\arraystretch}{1.15}
  \caption{\textbf{Training settings for $\pi_{0.5}$.} Global batch size counts samples across all workers per update.}
  \label{tab:appendix_training}
  \begin{tabularx}{\linewidth}{@{}l>{\raggedright\arraybackslash}X>{\raggedright\arraybackslash}X@{}}
    \toprule
    Setting & Stage~I (motion alignment) & Stage~II (effective supervision) \\
    \midrule
    Initialization & Pretrained $\pi_{0.5}$ & Final Stage~I checkpoint \\
    Action interface & 39D whole body & 19D upper body \\
    Update steps & 150,000 & 70,000 \\
    Global batch size & 256 & 128 \\
    Trainable modules & Language model and action expert & Full VLA and task-specific modules \\
    \midrule
    \multicolumn{3}{@{}l}{\textit{Shared optimization settings}} \\
    Optimizer & \multicolumn{2}{l@{}}{AdamW} \\
    Learning rate & \multicolumn{2}{l@{}}{Linear warmup to $2.5\times10^{-5}$ over 1,000 steps, then cosine decay to $2.5\times10^{-6}$} \\
    \bottomrule
  \end{tabularx}
  \end{small}
\end{table}

\subsubsection{Stage~I counterfactual language objective}
\label{app:stage1_counterfactual}

\textbf{Instruction pairs.} The two branches share the same $\pi_{0.5}$ parameters. The first receives the original motion description $\ell$. In the counterfactual branch, we clear both the task and subtask text while retaining the prompt template and proprioceptive state.

\Needspace{8\baselineskip}
\textbf{Per-sample flow-matching loss.} We draw $\epsilon\sim\mathcal{N}(0,I)$ and $b\sim\operatorname{Beta}(1.5,1.0)$ once per sample and set $\tau=0.999b+0.001$. For each instruction $p\in\{\ell,\ell^-\}$, the model predicts velocity $v_\tau(p)$ from $A_t^\tau=\tau\epsilon+(1-\tau)A_t$ with target $u_\tau=\epsilon-A_t$. The binary mask $M_{kd}$ selects valid entries at step $k$ and channel $d$. The loss is
{
\begin{equation}
  \mathcal{L}(p)
  = \frac{\sum_{k,d} M_{kd}\min\!\left\{\bigl(v_{\tau,kd}(p)-u_{\tau,kd}\bigr)^2,c\right\}}
         {\max\!\left\{1,\sum_{k,d}M_{kd}\right\}},
  \label{eq:app_stage1_flow_loss}
\end{equation}
}
where $c$ caps each squared error at $16$ by default. Both branches use the same mask.

\textbf{Ranking loss.} The default settings in Eqs.~\eqref{eq:cf} and~\eqref{eq:stage1} are $\beta=1$, $\delta=0.1$, and $\lambda_{\mathrm{cf}}=1$. The counterfactual term reaches its floor and contributes no gradient when $\mathcal{L}(\ell^-)-\mathcal{L}(\ell)$ exceeds $-\log(e^\delta-1)/\beta\approx2.25$.

\Needspace{5\baselineskip}
\subsection{Motion-to-text annotation}
\label{app:motion_annotation}
\begingroup
\textbf{Bilingual supervision.}
We train a shared caption decoder on Chinese and English descriptions. We normalize human-written and rule-based captions to specify the body parts involved, laterality, movement direction, changes in pose, and the order of movements. We remove references to objects or scene details that the X2 motion alone cannot establish.

\textbf{X2 motion captioner.}
A temporal convolutional encoder extracts features from each window of X2 motion. Vector quantization converts these features into discrete motion tokens. The T5-base encoder processes the tokens together with a captioning instruction, and the decoder generates the description autoregressively.

\textbf{Alignment with future actions.}
We extract complete 50-frame windows from X2 trajectories at 30\,Hz with a stride of one frame. Let $q_t$ denote the 39-dimensional configuration at frame $t$. In Stage~I, each action target is the next configuration, $a_t=q_{t+1}$. The captioner describes the entire target chunk $A_t=(q_{t+1},\ldots,q_{t+50})$. For example, given state $s_{22}$, the caption and the action targets both cover frames~23--72 (Figure~\ref{fig:appendix_motion_captions}).

\textbf{Stage~I policy training.}
We train the VLA on motion instructions in both Chinese and English. When preparing each training example, we select one of the two captions with equal probability and use it as $\ell$. Both captions describe the same target chunk $A_t$. When we mirror a trajectory, we also swap the words for left and right in the selected language.

\begin{figure}[!htbp]
  \centering
  \includegraphics[width=0.95\linewidth]{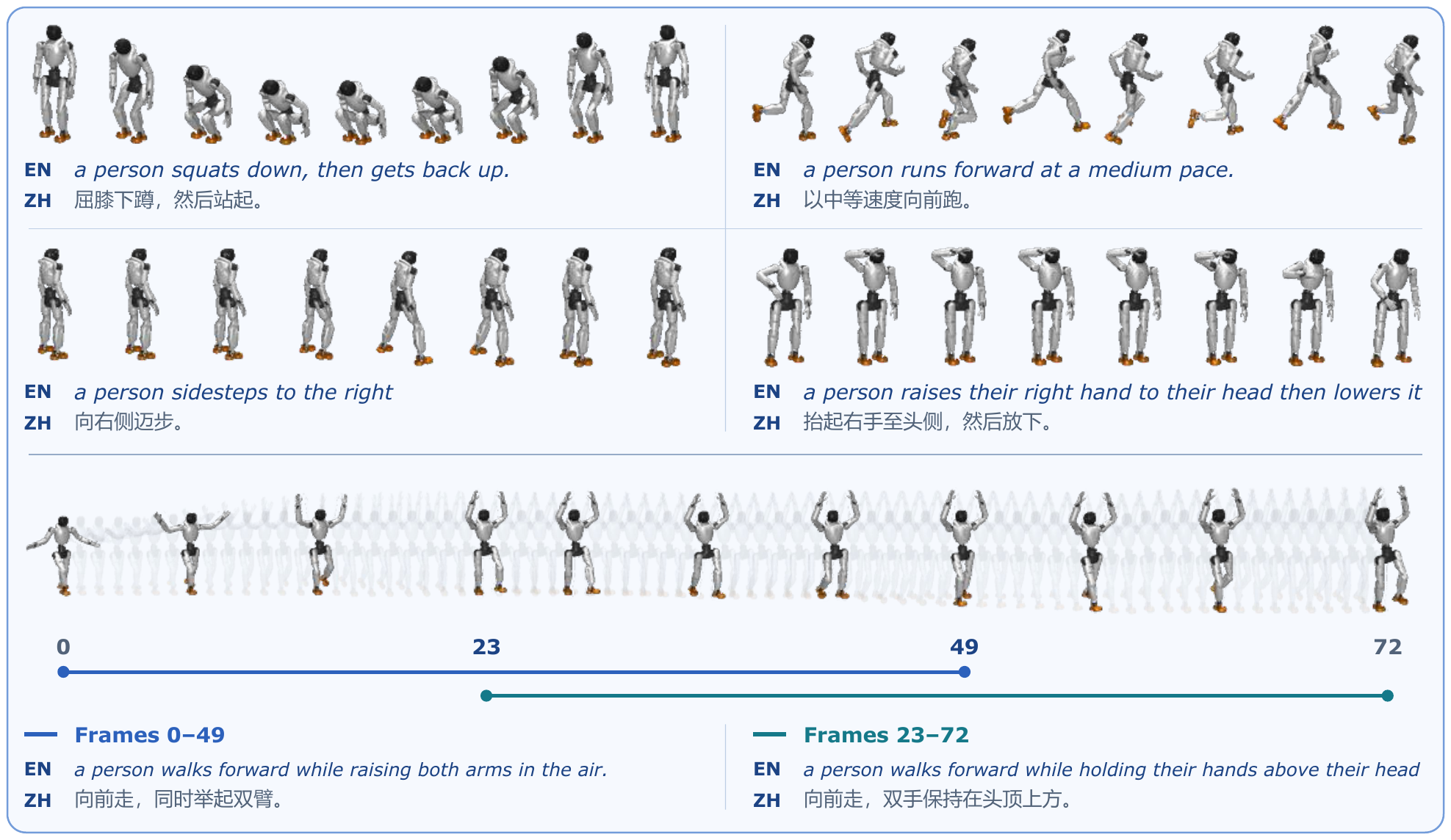}
  {
  \caption{\textbf{Temporal alignment of overlapping motion windows.} The bottom strip shows two selected windows from one trajectory. X2 raises its arms while walking in frames~0--49 and holds them overhead in frames~23--72. The blue outline marks the overlap (frames~23--49). Training windows start one frame apart. The English examples come from an earlier captioner operating on human-motion features. The Chinese text translates these examples for the figure.}
  \label{fig:appendix_motion_captions}
  \par}
\end{figure}
\par\endgroup

\Needspace{5\baselineskip}
\subsection{Task inputs and validity rules}
\label{app:task_validity}
Figure~\ref{fig:appendix_training_data} summarizes preprocessing for both training stages. The settings below describe the 19D $\pi_{0.5}$ policy on X2 with full-state input.

\begin{figure}[!ht]
  \centering
  \includegraphics[width=\linewidth]{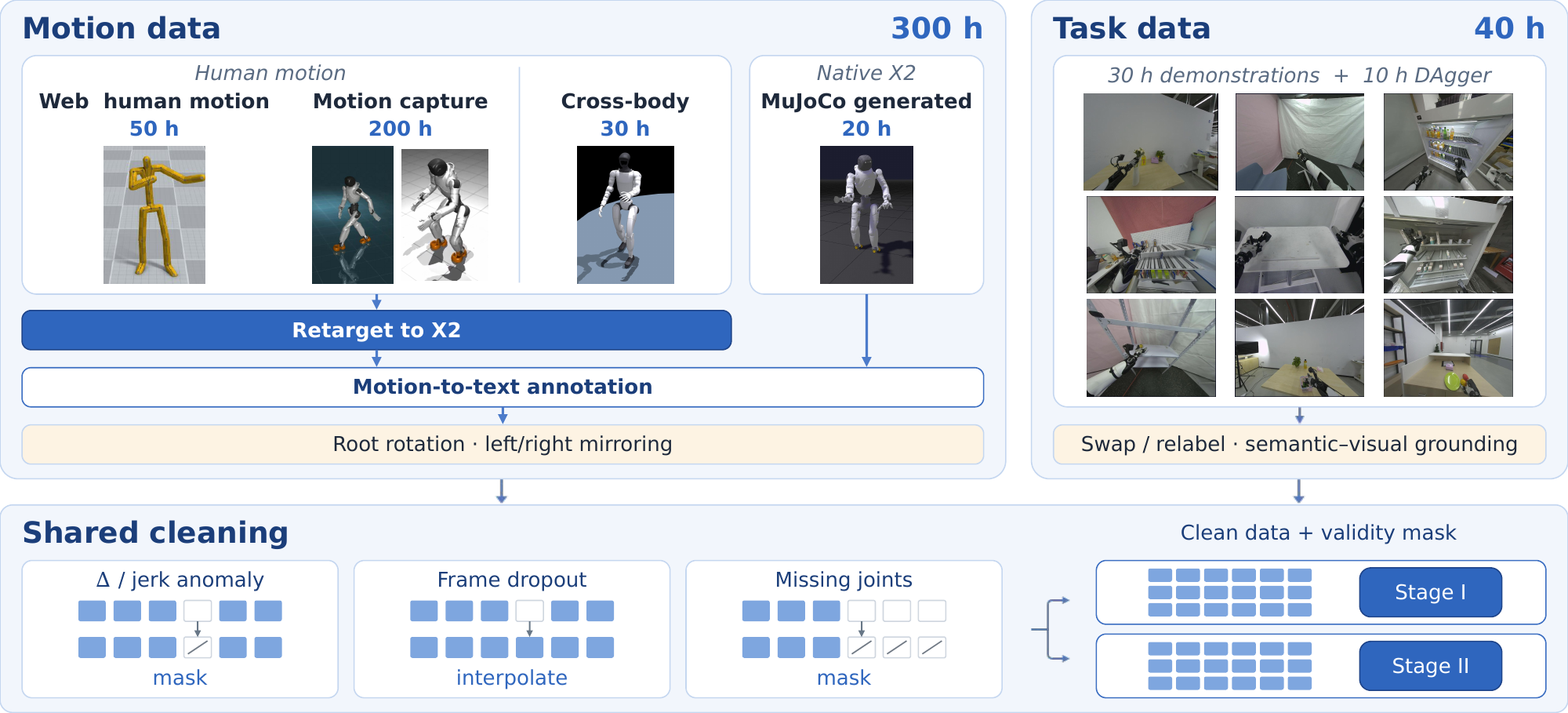}
  \par
    \caption{\textbf{Training data and shared preprocessing.} The lower panel shows how both stages handle missing and abnormal targets. The labels $\Delta$ and \emph{jerk} denote first and third finite differences of joint angles.}
  \label{fig:appendix_training_data}%

\end{figure}

\textbf{Segment boundaries and joint discontinuities.} After interpolation of isolated missing frames, a new segment starts at a remaining gap in the stored frame indices, a nonincreasing timestamp, a time gap above $0.16$\,s, or a change in task, subtask, or selected recording interval. The X2 data converter flags frame $i$ if any monitored joint angle $q_i$ satisfies $|q_i-q_{i-1}|>10^\circ$ or $|q_i-3q_{i-1}+3q_{i-2}-q_{i-3}|>15^\circ$. A flag on the conditioning frame excludes the entire chunk from action and kinematic supervision. A flag on a future frame excludes just that step.

\textbf{Left--right augmentation (random swap).} We mirror each sample with probability $0.5$. We use the mirrored head view described in Appendix~\ref{sec:hardware_setup}, swap the wrist views, and flip both horizontally. The target masks and validity flags follow their views. We mirror the joint positions, velocities, previous command, and action targets, and exchange \emph{left} and \emph{right} in the instruction. We skip this transform if any required image is entirely black.

\textbf{Temporal weighting.} We index each 50-step chunk from $j=1$ to $j=50$. The relative weight is $1$ for $j\leq15$ and $0.25+0.75\exp[-(j-15)/8]$ thereafter. We normalize the 50 weights to unit mean.

\begin{table}[!htbp]
  \centering
  \small
  \renewcommand{\arraystretch}{1.16}
  \caption{\textbf{Stage~II losses in Eq.~\eqref{eq:stage2}.} Valid steps pass the joint checks and lie within the segment.}
  \label{tab:stage2_validity}
  \begin{tabularx}{\linewidth}{@{}lc>{\raggedright\arraybackslash}X@{}}
    \toprule
    Loss & Weight & Contributions to the mean \\
    \midrule
    Action & $1$ & Available channels at valid steps, with the temporal schedule above. \\
    Kinematic & $0.3$ & Equal contributions from all 16 task-space components at valid steps with complete 19D absolute targets, using the same temporal schedule. \\
    Visual & $0.002$ & All 50 queries per guided layer, including padded positions, for samples with a target patch in at least one view. \\
    \bottomrule
  \end{tabularx}
\end{table}

\Needspace{5\baselineskip}
\subsubsection{Visual guidance}
\label{app:visual_guidance}
\begingroup\color{black}
\hypersetup{linkcolor=black}
\textbf{From boxes to target patches.} For each view, we apply the same geometric transforms to the image and the union $B$ of its target boxes. We divide the $224\times224$ image into a $16\times16$ grid. Each patch $P$ contains $14\times14$ pixels, of which a fraction $|P\cap B|/|P|$ falls inside the boxes. We select patches with coverage of at least $15\%$ in the head view and $50\%$ in each wrist view. If no patch meets the threshold for a valid, nonempty mask, we retain the patch with the highest coverage in that view. Empty or invalid masks contribute no patches.

\textbf{Attention over multiple views.} In layers~9--12 of the action expert, we average the auxiliary attention probabilities of heads~0 and~1 and sum them over the selected patches across all views. This gives a single target mass $p$ per layer and query, using the original attention normalization over all keys. We evaluate the logarithm in Eq.~\eqref{eq:vis} as $\log\max(p,10^{-6})$. We set $\lambda_{\mathrm{vis}}=0.002$, following the setting in GuidedVLA~\cite{guidedvla}.

\textbf{Depth routing and fusion.} Layers~5, 7, 9, and~11 of the frozen Depth Anything~3 encoder~\cite{depthanything3} supply features to action-expert layers~9, 10, 11, and~12, respectively (zero-based indices). At each level, a learned convolution merges nonoverlapping $4\times4$ blocks of the $16\times16$ feature grid into 16 tokens. Layer-specific projections map these tokens to keys and values for depth heads~2 and~3. When the head image is unavailable, these heads use the standard keys and values. In each guided layer, a learned sigmoid gate scales each auxiliary head's output before projection and residual fusion (Figure~\ref{fig:appendix_visual_adapter}).

\endgroup

\begin{figure}[!ht]
  \centering
  \includegraphics[width=0.90\linewidth]{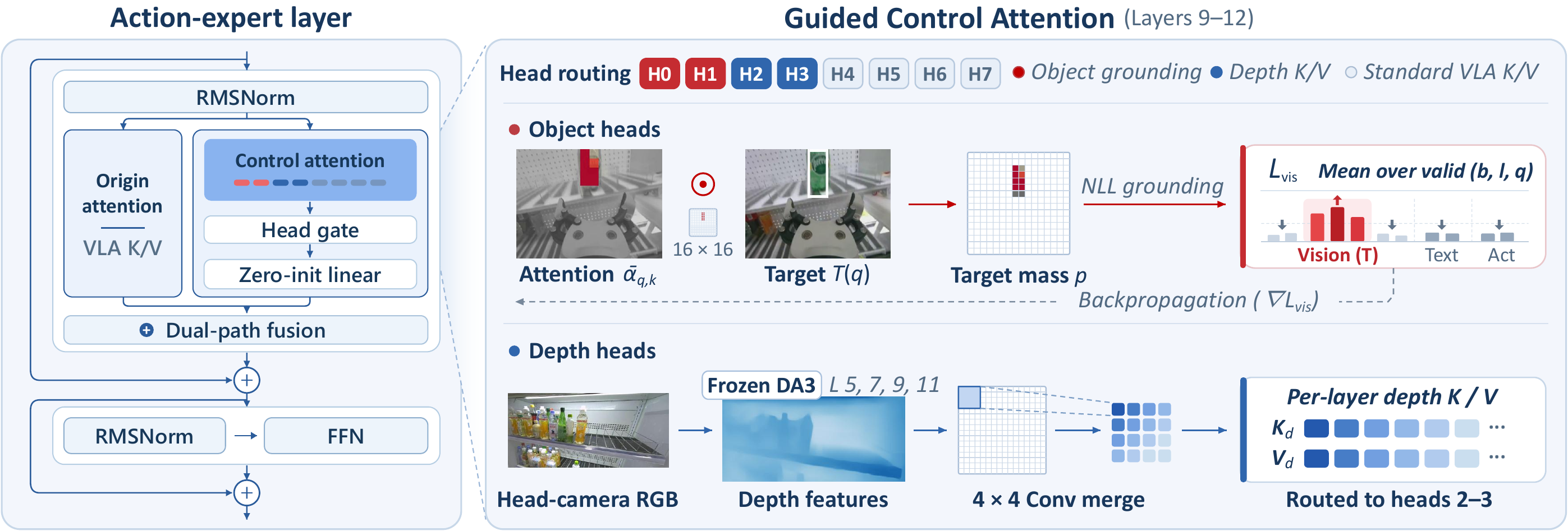}
  \color{black}
  \hypersetup{linkcolor=black}
  \caption{\textbf{Object and depth guidance in action-expert layers~9--12.} The upper row shows how the target mask selects attention weights from heads~0 and~1 to compute the target mass $p$. The lower row shows how intermediate DA3 features provide 16 depth tokens per layer for the keys and values of heads~2 and~3.}
  \label{fig:appendix_visual_adapter}
\end{figure}

\begingroup\color{black}
Figure~\ref{fig:appendix_visual_guidance} compares action-query attention across head and wrist views for a baseline policy trained without the target-region loss $\mathcal{L}_{\mathrm{vis}}$ and a region-supervised policy trained with this loss. For each product, we selected one shelf-picking frame with the target annotated in at least two views. We evaluated both policies at training step 70,000 on the same images and recorded actions, with flow time $\tau=0.5$ and noise set to zero.

\endgroup

\begin{figure}[!ht]
  \centering
  \includegraphics[width=0.90\linewidth]{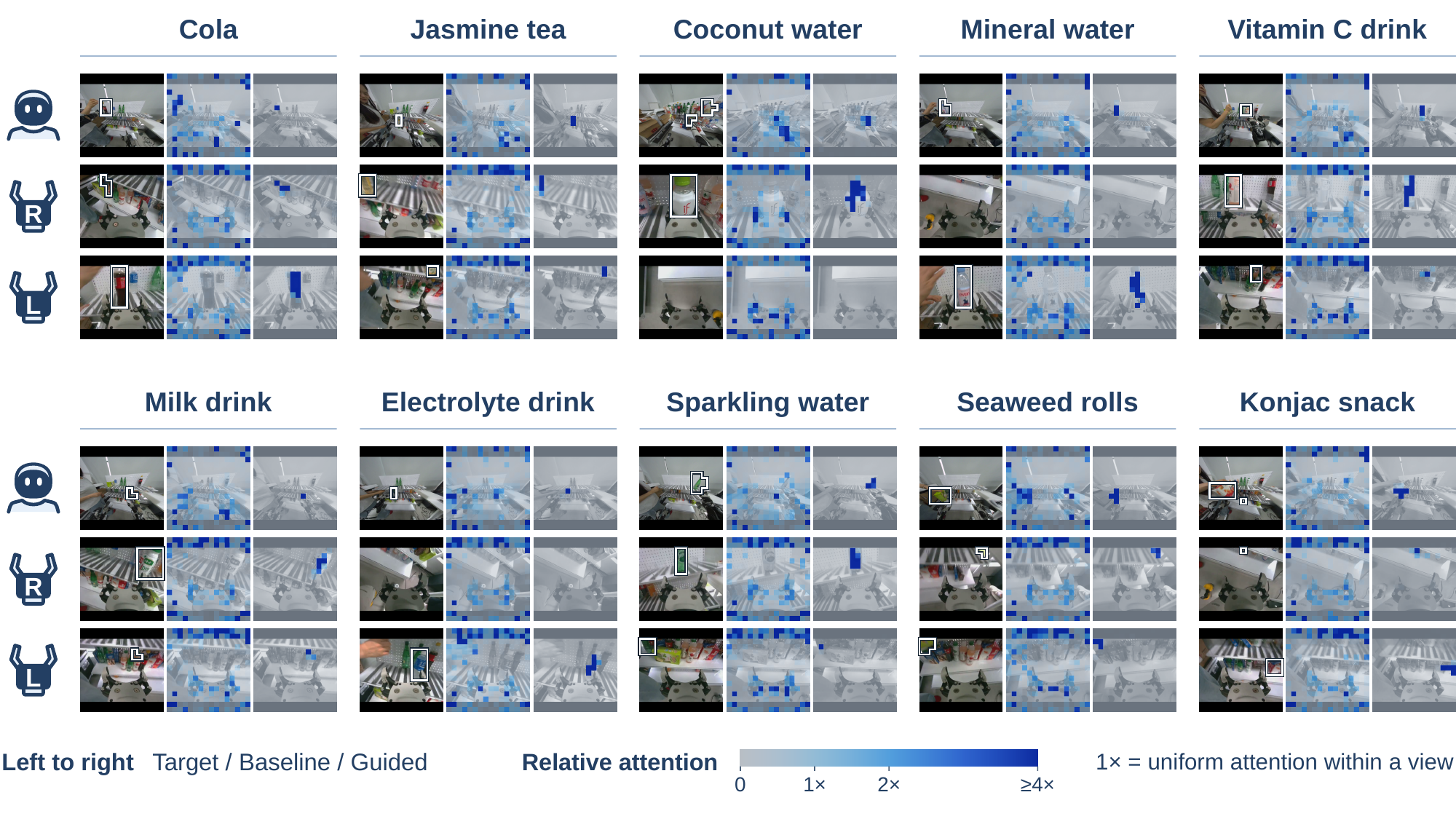}\par
  \color{black}
  \caption{\textbf{Action-query attention during shelf picking.} White outlines mark target patches. Each row compares the baseline policy's original branch with the guided policy's auxiliary branch. We show guided maps only for views with marked targets. Each map averages 50 queries over heads~0 and~1 in layers~9--12.}
  \label{fig:appendix_visual_guidance}
\end{figure}

\subsubsection{Reference-image-guided localization details}
\label{app:reference_localization}
\begingroup
\textbf{Representation and scoring.} We crop each proposal to its mask bounds, zero the normalized background pixels, and resize the crop to a rectangular grid of at most 256 patches of size $16\times16$ pixels. Reference crops use their registered foreground masks. A shared residual adapter applies layer normalization, a $1024\mathbin{\to}256\mathbin{\to}1024$ MLP with GELU, a residual addition, and $\ell_2$ normalization to the final DINOv3 patch tokens. For candidate tokens $q_i$ and reference tokens $r_j$ with foreground fractions $w_i$ and $v_j$, the directional score and its bidirectional combination are
\begin{equation}
  F(Q,R)=\frac{\sum_i w_i\max_{j:v_j>0} q_i^\top r_j}{\sum_i w_i},
  \qquad
  S_\alpha(Q,R)=\alpha F(Q,R)+(1-\alpha)F(R,Q).
  \label{eq:reference_maxsim}
\end{equation}
We set $\alpha=0.75$ to give more weight to matches from the visible candidate to the reference. Each SKU has two reference photographs, each yielding a full crop and an upper-half crop.
\endgroup

\begingroup
\textbf{Matcher training.} We train the last two DINOv3 blocks and the adapter for 100,000 steps on 428,260 records from Grocery Products, Products-10K, Products-6K, RP2K, and RPC. We sample a dataset in proportion to the square root of its size, then draw 32 SKUs with two source slots and two views per slot. Query augmentations simulate occlusion, truncation, viewpoint changes, and image degradation. Supervised contrastive learning~\cite{supcon} uses symmetric scores ($\alpha=0.5$, temperature $0.07$) with same-SKU positives. We then freeze DINOv3 and train only the adapter for 600 steps on 220 robot crops from distinct recordings. Each batch pairs a rotating anchor SKU with a commonly confused SKU and two random SKUs, with two recordings and two lightly augmented views per SKU.
\endgroup

\begingroup
\textbf{Online cues on the physical X2.} The reference detector keeps up to 16 top-scoring matches per camera with scores of at least $0.4$. Between detections, the tracker updates each instance mask. We overlay its bounding box on the image supplied to the policy. Figure~\ref{fig:reference_guided_localization} shows the full localization pipeline on a head-camera frame and detections across three synchronized cameras for eight additional SKUs.
\endgroup

\begin{figure}[!htbp]
  \centering
  \includegraphics[width=\linewidth]{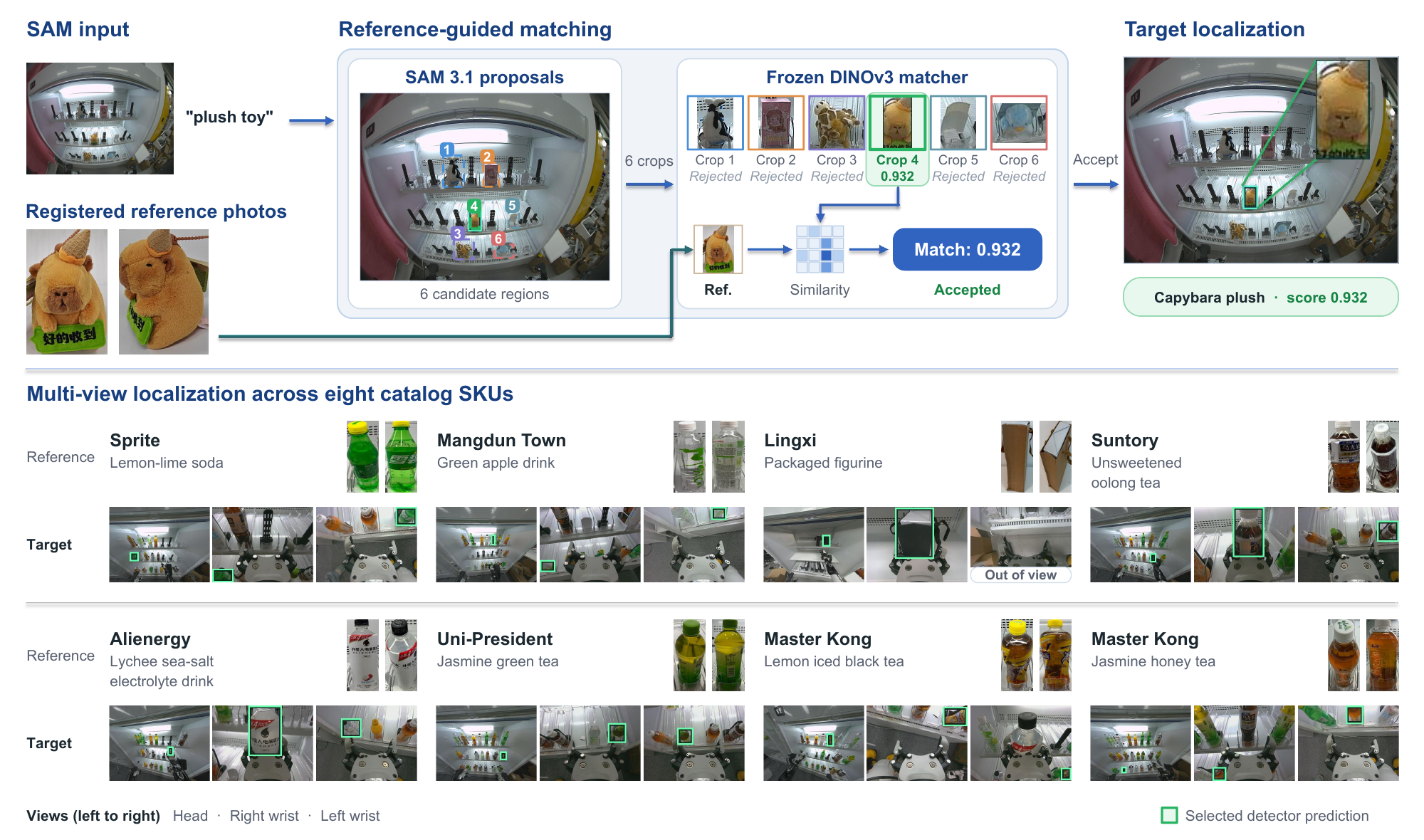}
  \caption{\textbf{Reference-guided SKU localization.} \textit{Top.} Given the prompt \emph{plush toy}, SAM~3.1 proposed six regions in a held-out head-camera frame. Using two reference photographs of the capybara plush and an eight-SKU catalog, the adapted DINOv3 matcher, held fixed during replay, accepted only the plush (score 0.932). The capybara SKU was absent from the 220 robot adaptation crops. This replay demonstrates localization without updating the matcher on the target SKU. \textit{Bottom.} Each block pairs two reference photographs of the requested SKU with synchronized head, right-wrist, and left-wrist camera images. Green boxes show selected detections.}
  \label{fig:reference_guided_localization}
\end{figure}

\Needspace{6\baselineskip}
\begingroup
\textbf{Evaluation on fixed proposals.} We use 8,425 fixed proposals from recordings held out of robot adaptation, with 7,291 from the standard catalog (17 SKUs) and 1,134 from a second catalog (8 SKUs). Labels come from task and recording metadata with targeted human review. Top-1 accuracy in Table~\ref{tab:reference_matcher} compares the highest-ranked SKU in each proposal's catalog with its label before thresholding.
\endgroup

\begin{table}[!htbp]
  \centering
  \small
  \caption{\textbf{SKU matching on 8,425 fixed proposals.} The two implementations use different numerical precision. Each pair of rows isolates one change, either robot adaptation or the addition of upper-half views.}
  \label{tab:reference_matcher}
  \begin{tabular}{llll}
    \toprule
    Implementation & Variant & Correct & Top-1 \\
    \midrule
    Research & Public-data matcher & 8,258 & 98.02\% \\
    Research & With robot adaptation & 8,374 & 99.39\% \\
    \midrule
    Deployment & Full references only & 8,352 & 99.13\% \\
    Deployment & Full and upper-half references & 8,373 & 99.38\% \\
    \bottomrule
  \end{tabular}
\end{table}

\begingroup
Adding upper-half crops in the deployment implementation yields 21 more correct matches overall, with one additional error in the second catalog.
\endgroup

\Needspace{8\baselineskip}
\begingroup\color{black}
\hypersetup{linkcolor=black}
\subsubsection{Kinematic augmentation}
\label{app:kinematic_augmentation}
\textbf{Observation tokens.} We compute forward kinematics (FK) from the X2 URDF using the three waist joints and seven joints in each arm. Let $T_h(q)=(R_h,p_h)$ denote the pose of hand $h\in\{L,R\}$ in the robot base frame, and let $J_h(q)$ map joint velocities to linear and angular velocity at the hand origin along base-frame axes. The nine tokens in Table~\ref{tab:x2_kin_tokens} encode 46 scalars. Each token has its own linear projection and follows the robot state tokens in the vision--language prefix. The absolute hand poses use position in metres and roll, pitch, and yaw in radians.

\begin{table}[!htbp]
\centering
\color{black}
\caption{\textbf{Nine kinematic input tokens for the X2 policy.} For paired tokens, the left arm precedes the right.}
\label{tab:x2_kin_tokens}
\small
\begin{tabularx}{\linewidth}{@{}ccX@{}}
\toprule
Tokens & Width per token & Feature at observation time $t$ \\
\midrule
1, 2 & 6 & Left and right hand poses from FK on the current state $s_t$. \\
3, 4 & 6 & Left and right hand poses from FK on the previous command $\bar a_{t-1}$. \\
5, 6 & 6 & Left and right hand velocities $J_h(q_t)\dot q_t$, using the measured joint velocities. \\
7 & 6 & Relative hand pose given by the displacement $p_R-p_L$ and the rotation vector of $R_L^\top R_R$. \\
8, 9 & 2 & Left and right elbow offsets from their respective shoulder-to-hand axes, in metres. \\
\bottomrule
\end{tabularx}
\end{table}

\Needspace{6\baselineskip}
\textbf{Elbow coordinates.} For each arm, let $s,e,p$ be the shoulder, elbow, and hand positions. The shoulder-to-hand axis $a=(p-s)/\|p-s\|$ defines a transverse plane with projector $P=I-aa^\top$. We project the base vertical $z=(0,0,1)^\top$ onto this plane to obtain $b=Pz/\|Pz\|$. The elbow offset $d=P(e-s)$ has coordinates $(d_1,d_2)=(d^\top b,d^\top(a\times b))$. If $\|p-s\|$ or $\|Pz\|$ falls below $10^{-9}$, we set the elbow coordinates and their Jacobian rows to zero.

\textbf{Jacobian and normalization.} We evaluate $J(q^{\mathrm{gt}}_k)\in\mathbb{R}^{16\times19}$ in physical units. Each arm contributes three translation rows, three rotation rows about the base axes, and two elbow rows. Both gripper columns are zero.

\looseness=-1
For quantile normalization in Eq.~\eqref{eq:task_residual}, the action, position, and elbow scales equal half the difference between the 99th and 1st percentiles of each training variable. We use unit scale for spans below $0.01$ and one radian for each angular row.

\textbf{Loss calibration and evaluation.} We compared gradient norms at the action output projection and chose $\lambda_{\mathrm{kin}}=0.3$ to keep the weighted kinematic and action gradients within the same order of magnitude. For Table~\ref{tab:x2_kin_open_loop}, we compute the arm-shape angle as $\operatorname{atan2}(d_2,d_1)$. We wrap differences in this angle and in each hand orientation angle to $[-\pi,\pi)$ before squaring.

\begin{table}[!htbp]
\centering
\color{black}
\small
\caption{\textbf{Open-loop evaluation on retail warehouse datasets from Shanghai and Chengdu.} The augmented policy adds the nine input tokens and the Jacobian loss. Both policies used the same initial noise and three Euler steps. We report mean squared error (MSE) over 5,538 valid steps for Shanghai and 2,983 for Chengdu. Drop (\%) is the relative reduction in MSE. For the Chengdu joint angles, we compute the drop from the displayed MSEs. Other entries retain the reported reductions.}
\label{tab:x2_kin_open_loop}
\setlength{\tabcolsep}{4pt}
\begin{tabular}{@{}lrrr@{\hspace{1em}}rrr@{}}
\toprule
 & \multicolumn{3}{c}{Shanghai} & \multicolumn{3}{c}{Chengdu} \\
\cmidrule(lr){2-4}\cmidrule(lr){5-7}
Metric & Baseline & Augmented & Drop (\%) & Baseline & Augmented & Drop (\%) \\
\midrule
Joint angle ($\mathrm{deg}^2$)      & 25.0 & 20.6  & 17.5 & 36.4 & 31.8 & 12.64 \\
Hand position ($\mathrm{cm}^2$)     & 5.59 & 4.18  & 25.2 & 12.3 & 9.15 & 25.8 \\
Hand orientation ($\mathrm{deg}^2$) & 284  & 234   & 17.7 & 1540 & 1370 & 11.5 \\
Elbow offset ($\mathrm{cm}^2$)      & 1.02 & 0.740 & 27.2 & 2.49 & 1.90 & 23.7 \\
Arm-shape angle ($\mathrm{deg}^2$)  & 12.4 & 9.98  & 19.9 & 45.3 & 33.5 & 25.8 \\
\bottomrule
\end{tabular}
\end{table}
\endgroup

\Needspace{10\baselineskip}
\subsection{Execution timing and feedback records}
\label{app:execution_details}

\subsubsection{Observation-aligned RTC and command history}
\label{app:rtc_timing}
\begingroup
\textbf{Stage~III RTC training.} We sample the prefix length uniformly from $\{0,\ldots,15\}$ per chunk. Prefix steps have zero flow time and only visual supervision. Action and kinematic weights (Appendix~\ref{app:task_validity}) start at $j=1$ on the suffix.
\endgroup

\begingroup
\textbf{Observation time.} X2 timestamps the synchronized camera frames and joint readings when it selects them. The runtime maps this time to the inference computer's clock and assigns slot $t$ if one command spans the entire uncertainty interval. The log of successful submissions supplies the history from $t$ to $n_t-1$ and the preceding target $\bar a_{t-1}$.
\endgroup

\begingroup
\textbf{Switch time.} For $t=100$ and $n_t=104$, the prefix covers submitted targets 100--103 and reserved targets 104--108. The new suffix starts at slot $100+9=104+5=109$ (Eq.~\eqref{eq:rtc_aligned_prefix}). The controller checks the reserve on receipt and at the switch, rejecting late predictions or any mismatch.
\endgroup

\begingroup
\textbf{Reserve and fallback.} The prefix limit in Table~\ref{tab:rtc_deployment} covers both history and reserve. If the uncertainty interval crosses a command boundary, the log has gaps, or the combined prefix is unsupported, RTC uses queued targets starting at $n_t$. If the queue cannot supply a supported prefix, RTC clears it and restarts with an empty prefix.
\endgroup

\begin{table}[!htbp]
  \begin{small}
  \centering
  \caption{\textbf{Observation-aligned RTC settings for X2 deployment.}}
  \label{tab:rtc_deployment}
  \renewcommand{\arraystretch}{1.1}
  \begin{tabular*}{\linewidth}{@{\extracolsep{\fill}}lrlr@{}}
    \toprule
    \textbf{Execution and inference} & \textbf{Value} & \textbf{Prefix and delay estimation} & \textbf{Value} \\
    \midrule
    Command frequency $1/\Delta$ & 30\,Hz & Maximum total prefix length $p_{\max}$ & 15 steps \\
    Prediction horizon $H$ & 50 steps & Delay window $|\mathcal W_t|$ & 5 predictions \\
    Replanning interval & 15 steps & Rounding tolerance $\eta$ & 0.5 step \\
    Denoising steps per prediction & 10 & Safety margin $m$ & 0 steps \\
    Average inference latency & $\sim$120--170\,ms & Average observation latency & $\sim$100--170\,ms \\
    \bottomrule
  \end{tabular*}
  \end{small}
\end{table}

\subsubsection{Runtime monitoring and recovery}
\label{app:runtime_recovery}
\begingroup
\textbf{Contact events.} The default monitor registers a pull against the freezer barrier after at least three pull warnings for the same arm spanning at least $0.5$\,s. Two successive checks without a warning reset the count.
\endgroup

\begingroup
\textbf{Data collection.} An anomaly automatically triggers a DAgger intervention (Appendix~\ref{app:dagger_segments}). After the intervention, RTC initializes the previous action $\bar a_{t-1}$ from the latest joint commands and resumes with an empty prefix.
\endgroup

\begingroup
\textbf{Autonomous inference.} When recovery begins, the controller saves the task prompt, sets a timer, and switches to the recovery prompt. The switch clears the queue and invalidates pending predictions. RTC retains the last command and starts with an empty prefix. When the timer expires, the controller restores the saved task prompt and resumes the same request. The log records the trigger time, arm, active prompt, gripper-opening decision, and scheduled return time.
\endgroup

\Needspace{10\baselineskip}
\subsubsection{DAgger correction segments and policy updates}
\label{app:dagger_segments}
\begingroup
\textbf{Correction segments.} We treat each expert intervention spanning slots $u$ through $v$ as a separate segment (Appendix~\ref{app:task_validity}). For $u\le i\le v$, a chunk starting at $i$ contains at most $\min(H,v-i+1)$ expert targets. For example, a chunk starting at $v-2$ can use the final three expert commands. The validity mask excludes all later slots, even when the autonomous policy resumes immediately.
\endgroup

\begingroup
\textbf{Data and updates.} From 20 hours of DAgger rollouts, we retain about 10 hours of expert corrections. We combine these with 30 hours of demonstrations, giving a demonstration-to-correction ratio of roughly $3{:}1$ by duration. We run three to five DAgger iterations, fine-tuning the VLA for 10,000 steps per iteration with the Stage~II objective.
\endgroup

\Needspace{7\baselineskip}
\subsubsection{RLT grasp control and replay}
\label{app:rlt_replay}
\begingroup
\textbf{Commands at handoff.} The replanning stride equals the number of commands the actor controls per chunk. The runtime records the VLA reference $A_t^{\mathrm{ref}}$, the actor proposal $U_t$, and the projected commands $\mathcal P_t(U_t)$ separately. Residual bounds and handoff ramps apply at execution independently of the optional penalties in Eq.~\eqref{eq:rlt_objective}.
\endgroup

\begingroup
\textbf{Replay.} Each transition pairs $x_t$ with the reference and projected action chunk and records the number $k$ of executed steps. For a nonterminal transition, the critics bootstrap from the next observation and reference with discount $\gamma^k$, where $\gamma$ is the per-step discount. A terminal transition includes the outcome of grasp and extraction and has zero bootstrap weight. Online updates train the actor and twin critics with the VLA and token encoder frozen.
\endgroup

\clearpage
\endgroup

\end{document}